\documentclass[11pt,a4paper]{article}
\usepackage[T1]{fontenc}
\usepackage[utf8]{inputenc}
\usepackage[a4paper,margin=28mm]{geometry}
\usepackage{amsmath,amsfonts,amsthm,amssymb,wasysym}
\usepackage{graphicx,graphbox,xcolor}
\usepackage{longtable,float,tabularx,booktabs,placeins,bm,rotating,caption,pdflscape}
\usepackage[numbers,square]{natbib}
\usepackage[hidelinks]{hyperref}
\hypersetup{pdftitle={Higher-order Graph Neural Networks for Maximum Constraint Satisfaction},pdfauthor={Yingzhi Tao}}
\newcommand{\runcsp}{RUN-CSP}

\newfam\msbfam

\theoremstyle{definition}

\newcommand{\RUNCSP}{RUN-CSP}
\newcommand{\Proposed}{TwoSet-RUN-CSP}

\numberwithin{equation}{section}

\title{Higher-order Graph Neural Networks for Maximum Constraint Satisfaction}
\author{Yingzhi Tao\\[3pt]\small Department of Informatics, King's College London}
\date{}
\begin{document}
\maketitle
\begin{abstract}
Constraint satisfaction problems (CSPs) provide a general framework for
	problems in which assignments must satisfy a set of constraints, while
	MAX-CSP seeks to satisfy as many constraints as possible. Graph neural
	networks such as RUN-CSP offer a learning-based approach to these problems,
	but standard message-passing GNNs have expressive limitations associated
	with the one-dimensional Weisfeiler--Leman test and store information mainly
	at individual variables. Inspired by set-based \(k\)-GNNs, this study
	proposes TwoSet--RUN-CSP, which extends RUN-CSP with a recurrent state for
	every unordered pair of variables while retaining its original variable
	messages, unsupervised objective, and variable-level output. Experiments on MaxIS, Max-2SAT, and regular MaxCut show that the proposed model improves size generalisation on MaxIS, with the improvement becoming more pronounced as graph size increases and reaching \(4.81\%\) at \(n=1600\), while showing a small performance decrease on Max-2SAT and a clearer
	decrease on Regular MaxCut. A local-only ablation further shows that removing sampled global pair connections has little effect on MaxIS and Max-2SAT, but causes a much larger performance decrease on Regular MaxCut. These results suggest that pair-level recurrent representations can be useful when they match the structure of the task, but do not provide a general advantage across binary MAX-CSPs.
\end{abstract}

\section{Introduction}
\label{sec:introduction}
Constraint satisfaction problems (CSPs) provide a common framework for tasks
in which many choices must satisfy a set of rules. They have been studied in
artificial intelligence for decades and have been applied to scheduling,
planning, resource allocation, system configuration, and verification
\cite{mackworth1977consistency,dechter2003constraint,rossi2006handbook}.
The same framework can also represent well-known problems such as Boolean
satisfiability, graph colouring, and MAX-CUT
\cite{dechter2003constraint,toenshoff2021graph}. Since CSPs can describe many
different problems, they are important in both theory and practice. In real
applications, limited resources and conflicting requirements may make it
impossible to satisfy every rule. Partial and maximum constraint satisfaction
deal with such over-constrained cases by searching for the best possible
solution \cite{freuder1992partial,rossi2006handbook}. For example, partial
weighted MaxSAT has been used to model staff scheduling problems in health
care, airlines, and transport services \cite{demirovic2019modeling}. This
study focuses on MAX-CSP, where the quality of a solution is measured by the
number of constraints it satisfies \cite{toenshoff2021graph}.

Many CSPs are computationally difficult, and the number of possible
assignments can grow rapidly as the instance size increases. Exact solvers
remain important, but they will take a longer time on difficult instances.
Heuristic methods can be faster, but they often need to be carefully designed
for each problem. However, learning-based methods provide another approach. A learning model can learn useful patterns from a group of related instances and then apply these patterns to new instances \cite{bengio2021machine,khalil2017learning}. These
methods do not replace classical solvers and do not guarantee an optimal
solution. Instead, they may provide a useful balance between solution quality,
running time, and the ability to solve many related instances. For this
reason, neural methods for CSPs and combinatorial optimisation are worth
further study.

Graph neural networks (GNNs) are a natural choice for this setting because the
variables and constraints of a CSP already form a relational structure. A GNN
can apply the same local update rule across the graph and collect information
from neighbouring parts over several rounds
\cite{scarselli2009graph,gilmer2017neural}. These shared updates also allow the
same model to process graphs with different structures and sizes. A recurrent
unit adds memory to this process. In particular, an LSTM can keep useful
information from earlier rounds and replace information that is no longer
needed \cite{hochreiter1997long}. In an iterative solver, this memory allows
the solution to be improved step by step instead of treating each update as a
separate decision. The combination of GNN message passing and LSTM updates is
therefore suitable for repeated reasoning over a constraint graph, although
it does not guarantee that the best solution will be found.

RUN-CSP combines these ideas in a single model for binary MAX-CSPs
\cite{toenshoff2021graph}. It uses recurrent graph message passing so that
variables can exchange information through their constraints, while an LSTM
updates the state of each variable over time. Its training objective is
calculated directly from the satisfied constraints, so optimal assignments or
other solution labels are not required during training. The original study
also showed that models trained on relatively small instances could be applied
to much larger ones. These properties make RUN-CSP a simple and general
starting point for this study.

However, RUN-CSP maintains recurrent states for individual variables and
remains a node-level message-passing model
\cite{toenshoff2021graph}. Standard models of this form are limited by
their close connection to 1-WL, which cannot distinguish some graph
structures
\cite{xu2019powerful,morris2019weisfeiler}. Higher-order methods inspired
by 2-WL instead use pair-level representations and can distinguish some
structures that 1-WL cannot
\cite{morris2019weisfeiler}. This suggests that pair-level states may
provide useful information beyond variable-level states. However, greater
expressive power does not necessarily improve optimisation performance.

To investigate this possibility, this study introduces TwoSet--RUN-CSP, an
extension of RUN-CSP inspired by the pair-representation idea of the set-based
\(2\)-GNN \cite{morris2019weisfeiler}. It retains RUN-CSP's main structure, while
adding a recurrent state for each unordered variable pair. The central
research question is whether these explicit pair representations can improve
solution quality and generalisation to larger instances across different binary MAX-CSP tasks.

The experiments give a task-dependent answer. On MaxIS, TwoSet--RUN-CSP is
slightly below the reproduced baseline on instances with 100 variables, but
outperforms it on instances with 400, 800, and 1,600 variables. The relative
improvement becomes more pronounced as graph size increases, reaching
\(4.81\%\) at \(n=1600\), despite the proposed model evaluating far fewer
candidate solutions. The proposed model shows a small performance decrease on Max-2SAT and a
clearer decrease on Regular MaxCut. A local-only ablation further shows that
removing sampled global pair connections has little effect on MaxIS, produces
only small and mixed changes on Max-2SAT, but causes a much larger performance
decrease on Regular MaxCut. The proposed model is therefore not generally a better solver. Instead, this study shows how pair-level recurrent representations can be integrated into
RUN-CSP and provides experimental evidence that they can bring advantages on
some tasks.

\section{Related Work}
\label{sec:related-work}

\subsection{Learning-Based Methods for CSP and MAX-CSP}
\label{subsec:learning-based-csp}

Before neural approaches, CSPs were mainly solved by constraint propagation,
backtracking, and local search \cite{dechter2003constraint}. MAX-CSP-related
problems also have strong specialized methods. For example, WalkSAT is a
stochastic local-search method used for SAT and MaxSAT
\cite{selman1993local}, while Loandra combines linear search with core-guided
reasoning for incomplete MaxSAT \cite{berg2019core}. For MaxCut, the
semidefinite-programming method of Goemans and Williamson provides a proven
approximation guarantee \cite{goemans1995improved}. These methods are
important baselines, however, they have to be specifically defined based on the tasks. This has motivated research on learned heuristics that can be
reused across related instance distributions.

The research of neural networks for combinatorial optimization began much earlier
than modern deep learning. Hopfield and Tank represented the Traveling
Salesperson Problem with continuous neuron states and an energy function
\cite{hopfield1985neural}. Boltzmann machines provided a related stochastic
energy-based framework \cite{ackley1985learning}, and neural energy models were
also applied to general constraint satisfaction \cite{adorf1990discrete}.
These approaches were attractive because they could search without optimal
solution labels. However, the objective and feasibility conditions had to be
encoded through carefully chosen energy terms and penalties. Their stability,
scalability, and solution quality were therefore sensitive to the formulation
and its parameters \cite{wilson1988stability,smith1999neural}.

Modern GNNs renewed interest in learning over combinatorial structures.
NeuroSAT performs message passing on a literal--clause graph and is trained
from a single satisfiability label for each formula \cite{selsam2019learning}.
Lemos et al. used a GNN to predict graph colorability
\cite{lemos2019graph}. These models learn useful structural representations,
but their main training target is a decision or classification result rather
than the number of satisfied constraints. A different group of methods uses a
neural network inside a conventional search process. S2V-DQN learns node
scores through Q-learning and greedily constructs solutions for graph
problems such as MaxCut \cite{khalil2017learning}. Li et al. combine graph
convolutions with guided tree search for Maximum Independent Set and related
problems \cite{li2018combinatorial}. For SAT, learned models have also been
used to select variables during stochastic local search
\cite{yolcu2019learning} or to predict a better initial assignment
\cite{zhang2020nlocalsat}. In these hybrid methods, learning improves one part
of the search, while the final solution is still produced by a hand-designed
search procedure.

Other work moves closer to direct neural optimization. Amizadeh et al.
trained a differentiable Circuit-SAT model without solution labels
\cite{amizadeh2019learning}. Yao et al. studied both policy-gradient training
and a differentiable relaxed objective for MaxCut
\cite{yao2019experimental}. Karalias and Loukas used the probabilistic method
to train distributions over feasible sets without labeled optima
\cite{karalias2020erdos}. Physics-inspired GNNs instead relax a binary
optimization objective into a differentiable loss and then project the output
back to discrete variables \cite{schuetz2022combinatorial}. More recently,
SAT-based Graph Attention Networks used t-norm-based messages and attention to
perform differentiable local search for weighted MaxSAT
\cite{moriyama2025graph}. These methods show a clear shift from predicting a
property of an instance to constructing a candidate solution. However, most
of them are designed for one problem, one objective form, or one search
procedure. 

\subsection{RUN-CSP and Higher-Order Graph Representation}
\label{subsec:runcsp-higher-order}

Within this literature, RUN-CSP introduced a recurrent, unsupervised GNN
framework that directly constructs candidate assignments for binary MAX-CSPs
\cite{toenshoff2021graph}. Compared with many earlier methods, it provides a
reusable framework that can be adapted across several tasks through
constraint-specific components. The original study also demonstrated
transfer from small training instances to much larger test instances. The
present study therefore adopts RUN-CSP as its direct baseline.

Later work continued the development of generic neural CSP solvers.
ANYCSP supports arbitrary constraint arities, relations, and domain sizes,
but uses a different reinforcement-learning search procedure
\cite{toenshoff2023one}. Although its design is different from RUN-CSP, it
further shows the value of reusable learning-based methods for CSPs.

Although RUN-CSP distinguishes constraint relations through relation-specific
messages, its persistent representations are maintained for individual
variables rather than variable pairs. It is therefore node-level in the
representation carried across recurrent iterations. Standard node-level
message-passing GNNs are theoretically linked to the one-dimensional
Weisfeiler--Leman test and cannot distinguish some graph structures
\cite{morris2019weisfeiler,xu2019powerful}. This connection motivates richer
representation units, but it does not prove that RUN-CSP must produce worse
solutions, because graph distinction and optimisation are different
problems.

Higher-order GNNs extend the representation from individual nodes to
groups of nodes. In the set-based \(k\)-GNN proposed by Morris et al., a
representation is maintained for each \(k\)-element subset of the graph
\cite{morris2019weisfeiler}. When \(k=2\), these representations correspond
to unordered pairs of nodes. Pair-level states can store information about
two variables directly, but they also require more memory and computation.

These two lines of work are complementary. RUN-CSP provides the recurrent
MAX-CSP framework used as the baseline, while set-based \(k\)-GNNs motivate a
different representation unit. This study combines them by adding recurrent
states for unordered variable pairs to RUN-CSP. The resulting architecture is
inspired by the set-based \(2\)-GNN, but it is not a direct implementation and
does not claim formal equivalence to \(2\)-WL. Its effect on solution quality
and size generalisation is therefore treated as an empirical question.

\section{Technical Background}
\subsection{Constraint Satisfaction Problems and Benchmark Tasks}
\label{subsec:csp_tasks}

Constraint Satisfaction Problems (CSPs) describe problems in which a set of
decisions must obey a collection of rules. Early work represented these rules
as networks of constraints and developed consistency methods for removing
impossible choices before or during search
\cite{montanari1974networks,mackworth1977consistency,freuder1978synthesizing}.
CSPs later became a standard framework for scheduling, configuration,
planning, and resource allocation
\cite{dechter2003constraint,rossi2006handbook}. The same framework can also
express many well-known graph and Boolean optimisation problems.

Following RUN-CSP, this study uses the same finite-domain formulation. A CSP
instance is a triple
\begin{equation}
	\mathcal{I}=(X,D,C),
	\label{eq:csp_instance}
\end{equation}
where $X=\{x_1,\ldots,x_n\}$ is a set of variables, $D$ is a finite domain of
possible values, and $C=\{c_1,\ldots,c_m\}$ is a set of constraints. A
constraint $c_j=(\boldsymbol{x}_j,R_j)$ contains an ordered tuple of variables
$\boldsymbol{x}_j=(x_{j_1},\ldots,x_{j_{r_j}})$ and an allowed relation
\begin{equation}
	R_j\subseteq D^{r_j}.
	\label{eq:csp_relation}
\end{equation}
The number $r_j$ is the \emph{arity} of the constraint. An assignment
$a:X\rightarrow D$ chooses one value for every variable. It satisfies $c_j$
when
\begin{equation}
	\bigl(a(x_{j_1}),\ldots,a(x_{j_{r_j}})\bigr)\in R_j.
	\label{eq:csp_satisfaction}
\end{equation}
A \emph{constraint language} $\Gamma$ is a finite collection of relations
over the same domain $D$. An instance whose relations all belong to $\Gamma$
is called a $\Gamma$-instance
\cite[Sec.~2]{toenshoff2021graph}
\cite[Chs.~1--2]{dechter2003constraint}.

The ordinary problem $\operatorname{CSP}(\Gamma)$ asks whether an assignment
satisfying every constraint exists. In contrast,
$\operatorname{MAX\text{-}CSP}(\Gamma)$ asks for an assignment that satisfies
as many constraints as possible:
\begin{equation}
	a^{*}\in\operatorname*{arg\,max}_{a:X\rightarrow D}
	\operatorname{Val}_{\mathcal{I}}(a),
	\qquad
	\operatorname{Val}_{\mathcal{I}}(a)
	=
	\sum_{j=1}^{m}
	\mathbf{1}\!\left[
	\bigl(a(x_{j_1}),\ldots,a(x_{j_{r_j}})\bigr)\in R_j
	\right].
	\label{eq:maxcsp_objective}
\end{equation}
Here, $\mathbf{1}[\cdot]$ equals $1$ when the condition is true and $0$
otherwise. A weighted version replaces each indicator by
$w_j\mathbf{1}[\cdot]$, so that constraints may have different importance.
This definition is standard in CSP and approximation theory
\cite{raghavendra2008optimal,toenshoff2021graph}.

A CSP is \emph{binary} when every relation has arity at most two. It then has a
natural graph representation: variables are vertices, binary constraints are
edges, and each edge records its relation. This last part is important because
two edges may impose different rules. All three tasks below can be described
using binary relations, although MAX-IS also has a separate objective over the
vertices. Table~\ref{tab:csp_task_mapping} gives a compact overview before the
four tasks are introduced in detail.

\begin{table}[ht]
	\centering
	\caption{CSP view of the three main tasks considered in this study
		\cite[Secs.~4.1--4.4]{toenshoff2021graph}.}
	\label{tab:csp_task_mapping}
	\small
	
	\begin{tabularx}{\textwidth}{
			@{}
			>{\centering\arraybackslash}p{0.15\textwidth}
			>{\hsize=0.3\hsize\centering\arraybackslash}X
			>{\hsize=1.5\hsize\raggedright\arraybackslash}X
			>{\hsize=1.3\hsize\raggedright\arraybackslash}X
			@{}
		}
		\toprule
		\multicolumn{1}{c}{Task}
		& \multicolumn{1}{c}{Domain}
		& \multicolumn{1}{c}{Local rule}
		& \multicolumn{1}{c}{Objective} \\
		\midrule
		MAX-2-SAT
		& $\{0,1\}$
		& Each clause excludes one Boolean pair
		& Maximise satisfied clauses \\
		\addlinespace
		MAX-CUT
		& $\{0,1\}$
		& Edge endpoints should lie on different sides
		& Maximise crossing edge weight \\
		\addlinespace
		MAX-IS
		& $\{0,1\}$
		& Adjacent vertices cannot both be selected
		& Maximise selected vertices \\
		\bottomrule
	\end{tabularx}
\end{table}
\FloatBarrier

\subsubsection{Maximum 2-Satisfiability (MAX-2-SAT)}
\label{subsubsec:max2sat}

Each Boolean variable $x_i$ uses the domain $D=\{0,1\}$:
\begin{itemize}
	\item $x_i=0$: $x_i$ is \emph{false};
	\item $x_i=1$: $x_i$ is \emph{true}.
\end{itemize}
A \emph{literal} is either a variable $x_i$ or its negation $\neg x_i$. A
2-CNF formula is a conjunction of clauses, with each clause containing at most
two literals. For example, $(x_1\lor\neg x_2)$ is false only when $x_1=0$ and
$x_2=1$. Therefore, every two-literal clause is a binary constraint that
excludes exactly one of the four Boolean pairs. Up to exchanging the order of
the two variables, the three relation forms are
\begin{equation}
	\begin{aligned}
		R_{x\lor y}
		&=\{(0,1),(1,0),(1,1)\},\\
		R_{\neg x\lor y}
		&=\{(0,0),(0,1),(1,1)\},\\
		R_{\neg x\lor\neg y}
		&=\{(0,0),(0,1),(1,0)\}.
	\end{aligned}
	\label{eq:max2sat_relations}
\end{equation}
For example, the middle relation excludes $(1,0)$, the only assignment that
makes $(\neg x\lor y)$ false
\cite[Sec.~4.1]{toenshoff2021graph}.

For clauses $C_1,\ldots,C_m$, MAX-2-SAT finds
\begin{equation}
	\max_{a\in\{0,1\}^{n}}
	\sum_{j=1}^{m}
	\mathbf{1}\!\left[C_j(a)=\mathrm{true}\right].
	\label{eq:max2sat_objective}
\end{equation}
Ordinary 2-SAT asks whether all clauses can be satisfied and is solvable in
linear time \cite{aspvall1979linear}. MAX-2-SAT is NP-hard because it must find
the best assignment even when no assignment satisfies every clause
\cite{garey1979computers}. A classical semidefinite programming method gives
an expected approximation ratio of approximately $0.87856$
\cite{goemans1995improved}.

\subsubsection{Maximum Cut (MAX-CUT)}
\label{subsubsec:maxcut}

Given an undirected graph $G=(V,E)$, MAX-CUT partitions the vertices into two
disjoint sets $S$ and $T$. Each vertex $v$ has a variable
$x_v\in D=\{0,1\}$:
\begin{itemize}
	\item $x_v=0$: vertex $v$ is placed in side $S$;
	\item $x_v=1$: vertex $v$ is placed in side $T$.
\end{itemize}
The two values are only labels for the sides. Their numerical order has no
meaning, and neither side is preferred. An edge $\{u,v\}$ crosses the cut
exactly when $x_u\neq x_v$, so its allowed relation is
\begin{equation}
	R_{\neq}=\{(0,1),(1,0)\}.
	\label{eq:maxcut_relation}
\end{equation}
The weighted objective is
\begin{equation}
	\max_{\boldsymbol{x}\in\{0,1\}^{|V|}}
	\sum_{\{u,v\}\in E}
	w_{uv}\,\mathbf{1}[x_u\neq x_v].
	\label{eq:maxcut_objective}
\end{equation}
For the unweighted problem, all $w_{uv}=1$, so the objective counts crossing
edges. A positive weight rewards placing the endpoints on different sides,
whereas a negative weight penalises doing so. MAX-CUT is NP-hard
\cite{karp1972reducibility}. For non-negative weights, the
Goemans--Williamson algorithm achieves an expected approximation ratio of
approximately $0.87856$ \cite{goemans1995improved}.

\subsubsection{Maximum Independent Set (MAX-IS)}
\label{subsubsec:maxis}

An independent set $I\subseteq V$ contains no pair of adjacent vertices. Each
vertex $v$ has a variable $x_v\in D=\{0,1\}$:
\begin{itemize}
	\item $x_v=0$: vertex $v$ is not selected;
	\item $x_v=1$: vertex $v$ is selected.
\end{itemize}
For every edge $\{u,v\}$, the pair $(1,1)$ is forbidden. The corresponding
relation is
\begin{equation}
	R_{\mathrm{IS}}
	=\{(0,0),(0,1),(1,0)\}.
	\label{eq:maxis_relation}
\end{equation}
MAX-IS then solves
\begin{equation}
	\max_{\boldsymbol{x}\in\{0,1\}^{|V|}}
	\sum_{v\in V}x_v
	\qquad
	\text{subject to}\qquad
	x_u+x_v\leq 1
	\quad\text{for every }\{u,v\}\in E.
	\label{eq:maxis_objective}
\end{equation}
The edge constraints enforce independence, while the separate objective
rewards a larger set. This distinction is essential: the all-zero assignment
satisfies every edge constraint but selects no vertex. Therefore, MAX-IS is
not simply a MAX-CSP that counts satisfied edge relations
\cite[Sec.~4.4]{toenshoff2021graph}. The word \emph{maximum} also differs from
\emph{maximal}: a maximal independent set cannot be enlarged by adding one
vertex, but another independent set may still be larger. Finding a maximum
independent set is NP-hard \cite{garey1979computers}.

\subsection{1-WL and $k$-WL}
The Weisfeiler--Leman (WL) family was developed in the study of the \emph{graph isomorphism problem}. That is to decide whether two graphs have the same structure, regardless of how the vertices are named. Exact graph comparison can be hard, so WL tests are created to provide efficient procedures for refining structural descriptions of vertices or groups of vertices. They are widely used as graph-isomorphism heuristics, as the basis of graph kernels, and as a theoretical tool for analysing the expressive power of graph neural networks (GNNs) \cite{babai1979canonical,grohe2017descriptive,shervashidze2011wl,morris2019weisfeiler}.

\subsubsection{The 1-WL Test}
\label{sec:one-wl}
The one-dimensional WL test, usually called \emph{1-WL} or \emph{colour refinement}, assigns a colour to every vertex. The initial colour is set by the node's label, while for an unlabelled graph, all vertices can start with the same colour. At iteration $t$, the colour of a vertex $v$ is updated from its previous colour and the multiset of colours in its neighbourhood \cite{morris2019weisfeiler}:
\begin{equation}
	c^{(t)}(v)=\operatorname{HASH}\!\left(c^{(t-1)}(v),
	\left\{\!\left\{c^{(t-1)}(u):u\in N(v)\right\}\!\right\}\right).
\end{equation}
The hash ensures each vertex receives a new colour based on both its current color and multiset of its neighbours color. Two vertices will receive the same color only if they strictly have the same both pieces of information \cite{morris2019weisfeiler,grohe2017descriptive}.

To compare two graphs, 1-WL is run on them parallelly. If the numbers of vertices receiving some colour differ, the graphs are certainly non-isomorphic. If the colour distributions remain identical, however, the test only reports that the graphs were \emph{not distinguished} -- they may be isomorphic, but it does not prove that they are isomorphic. Thus, passing the 1-WL test is a necessary but not sufficient condition for two graphs to be isomorphic.

The reason is that 1-WL can not distinguish some of the graphs. During the 1-WL test, each iteration collects information from one additional step away: after one iteration, a node summarises its direct neighbours; after two iterations, it also receives indirect information from the neighbours of its neighbours. After \(t\) iterations, its colour can therefore be viewed as a compressed description of its \(t\)-step neighbourhood.

\begin{figure}[t]
	\centering
	\includegraphics[width=0.75\linewidth]{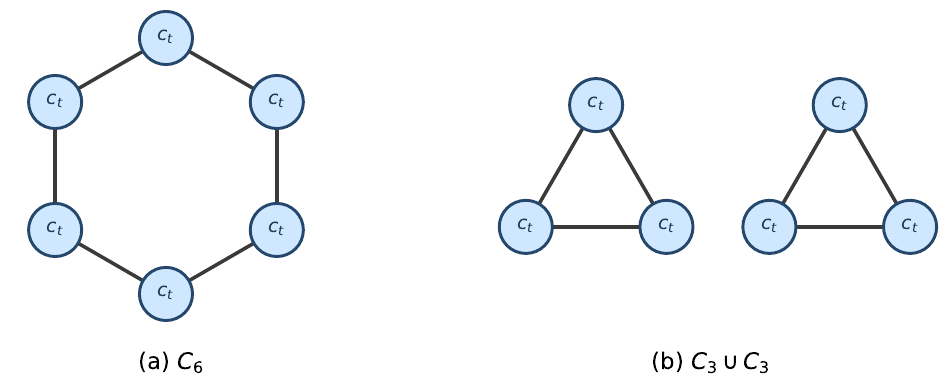}
	\caption{A simple counterexample for the 1-WL test. The graphs $C_6$ and $C_3 \cup C_3$ are non-isomorphic, but 1-WL assigns the same colour to every vertex in both graphs when all vertices start from the same initial colour.}
	\label{fig:counterexample_c6_c3}
\end{figure}

However, this description is not complete. The 1-WL test only aggregates the multiset of neighbour colours and may lose information about how those neighbours are connected. Consequently, highly regular or symmetric graphs may give the same colour to many or all nodes, even when their global structures are different. A simple counterexample is given by the cycle graph \(C_6\) and the disjoint union \(C_3 \cup C_3\) of two triangles, which is shown in Figure~\ref{fig:counterexample_c6_c3}. Both graphs have six vertices, and every vertex has degree two. If all the vertices are initialized with the same colour, they continue to receive the same colour in every iteration of 1-WL. There are also known families of, not a single counterexample, non-isomorphic graphs that 1-WL cannot distinguish \cite{cai1992optimal}. Therefore, different colour histograms prove that two graphs are non-isomorphic, whereas identical histograms only mean that 1-WL has failed to distinguish them.

\subsubsection{The $k$-WL and 2-WL Test}

For $k\geq 2$, the $k$-dimensional Weisfeiler--Leman test ($k$-WL) generalizes 1-WL from individual vertices to ordered $k$-tuples. Given a graph $G$, it assigns a colour to every tuple
$\mathbf{v}=(v_1,\ldots,v_k)\in V(G)^k$ and refines these colours by replacing one coordinate at a time with every vertex in the graph \cite{grohe2017descriptive,morris2019weisfeiler}. Because the tuples are ordered, changing the order of the same vertices produces a different tuple, although the two tuples may still receive the same colour. Repeated vertices are also allowed.

Using tuples allows $k$-WL to capture structural relations that may be missed by 1-WL, although the number of tuples and the computational cost grow quickly with $k$ \cite{cai1992optimal,morris2019weisfeiler}. To make the procedure concrete, the following description specializes the general algorithm to 2-WL, whose objects are ordered pairs $(u,v)\in V(G)^2$. Its refinement is described in three main steps.

The first step is to initialize the colour of each ordered pair according to its \emph{atomic type}. It records whether two positions contain the same vertex, whether the corresponding vertices are adjacent or non-adjacent\cite{morris2019weisfeiler,grohe2017descriptive}. For 2-WL on a simple unlabelled graph, this definition gives the following three cases \cite[see the discussion following Eq.~(2)]{morris2019weisfeiler}:
\begin{equation}
	c_2^{(0)}(u,v)=
	\begin{cases}
		c_{\mathrm{same}}, & u=v,\\
		c_{\mathrm{adjacent}}, &
		u\neq v \text{ and } \{u,v\}\in E(G),\\
		c_{\mathrm{nonadjacent}}, &
		u\neq v \text{ and } \{u,v\}\notin E(G).
	\end{cases}
	\label{eq:2wl_initialization}
\end{equation}

\begin{figure}[t]
	\centering
	\includegraphics[width=0.82\linewidth]{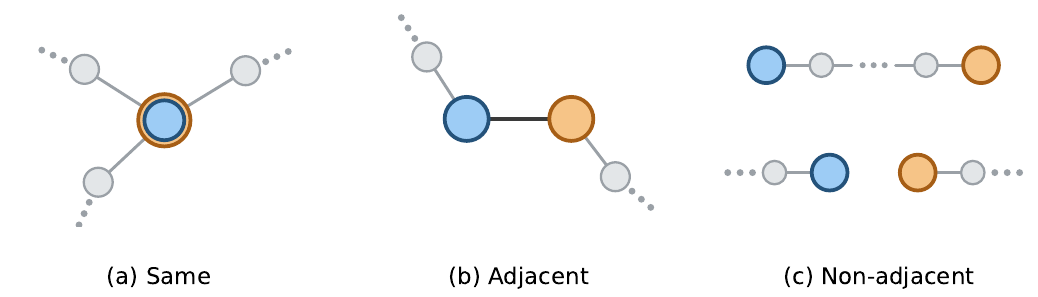}
	\caption{Initialization in 2-WL for an unlabelled graph. From left to right, the three basic pair types are: the same vertex, two adjacent vertices, and two distinct non-adjacent vertices(even if they are disconnected). Each type receives a different initial colour.}
	\label{fig:2wl-initialization}
\end{figure}
As shown in Fig.~\ref{fig:2wl-initialization}, these cases correspond to the same vertex in both positions, two distinct adjacent vertices, and two distinct non-adjacent vertices. Here, non-adjacent means that no edge directly joins $u$ and $v$. The vertices may still be connected by a longer path, or they may lie in different connected components.

If the graph is labelled, then the initialization becomes more refined. Two vertices with same structure but different node's label will receive different assigned colour, while they will receive the same colour assignment only if they have the same structure and node's label.

The second step collects information by replacing one coordinate at a time. For a target pair $(u,v)$, 2-WL constructs two
coordinate-replacement neighbourhoods. Following the general definition of the $j$-th tuple neighbourhood in Morris et al.~
\cite[Eq.~(2)]{morris2019weisfeiler}, these neighbourhoods are 
\begin{equation}
	\mathcal{N}_1(u,v)
	=
	\{(w,v)\mid w\in V(G)\},
	\qquad
	\mathcal{N}_2(u,v)
	=
	\{(u,w)\mid w\in V(G)\}.
	\label{eq:2wl_coordinate_neighbourhoods}
\end{equation}

\begin{figure}[tbp]
	\centering
	\includegraphics[width=0.98\linewidth]
	{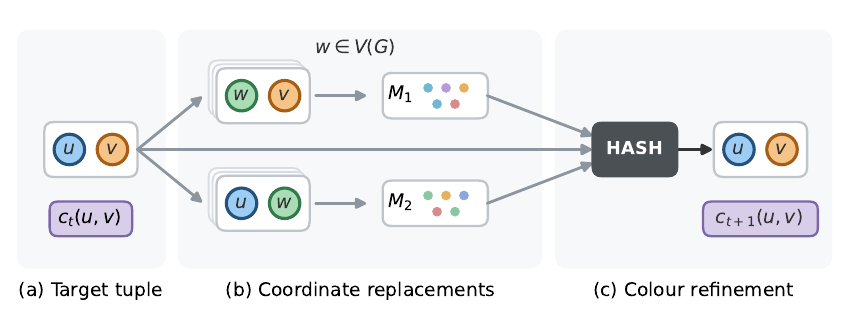}
	\caption{One refinement round of 2-WL for an ordered pair $(u,v)$.
		Each vertex $w\in V(G)$ replaces the first and second coordinates
		separately, producing two colour multisets $M_1$ and $M_2$.
		These multisets, together with the previous colour of $(u,v)$,
		determine its new colour.}
	\label{fig:2wl-refinement}
\end{figure}

As illustrated in Fig.~\ref{fig:2wl-refinement}, the first neighbourhood replaces the first coordinate while keeping $v$ fixed, whereas the second replaces the second coordinate while keeping $u$ fixed. Importantly, $w$ ranges over every vertex in $G$, not only over vertices adjacent to $u$ or $v$.

For each neighbourhood, 2-WL collects the pair colours from refinement round $t$. Since both the colours and their numbers of occurrences matter, the collected information is represented as a multiset \cite[Eqs.~(3)--(4)]{morris2019weisfeiler}:
\begin{equation}
	M_1^{(t)}(u,v)
	=
	\left\{\!\left\{
	c_2^{(t)}(w,v)
	\mid w\in V(G)
	\right\}\!\right\},
	\qquad
	M_2^{(t)}(u,v)
	=
	\left\{\!\left\{
	c_2^{(t)}(u,w)
	\mid w\in V(G)
	\right\}\!\right\}.
	\label{eq:2wl_colour_multisets}
\end{equation}

The third step updates the colour of the target pair. Its previous colour and the two colour multisets are combined using an injective hash function, following the $k$-WL update rule of Morris et al.~ \cite[Eqs.~(3)--(4)]{morris2019weisfeiler}:
\begin{equation}
	c_2^{(t+1)}(u,v)
	=
	\operatorname{HASH}\!\left(
	c_2^{(t)}(u,v),
	M_1^{(t)}(u,v),
	M_2^{(t)}(u,v)
	\right).
	\label{eq:2wl_colour_update}
\end{equation}

Here, $\operatorname{HASH}$ represents an injective relabelling rather than a conventional cryptographic hash. Two ordered pairs receive the same new colour exactly when their previous colours and their two corresponding multisets are identical. The two multisets are kept separate so that 2-WL remembers which coordinate was replaced.

This process is repeated for every ordered pair. Because the previous colour is included in each update, existing colour classes may split but cannot merge. Refinement stops when another round produces no further split, meaning that the colouring of $V(G)^2$ has stabilized \cite{grohe2017descriptive,morris2019weisfeiler}.

After stabilization, the resulting pair colours can be used to compare two graphs $G$ and $H$. The algorithm must use the same
colour encoding for both graphs, which can equivalently be achieved by running 2-WL on their disjoint union. At a stable round $T$, the two multisets of pair colours are compared \cite{grohe2017descriptive,morris2019weisfeiler}:
\begin{equation}
	\left\{\!\left\{c_{2,G}^{(T)}(u,v):(u,v)\in V(G)^2\right\}\!\right\}\neq\left\{\!\left\{c_{2,H}^{(T)}(x,y):(x,y)\in V(H)^2\right\}\!\right\}\Longrightarrow G\not\cong H.
	\label{eq:2wl_graph_comparison}
\end{equation}

If the two multisets differ, the graphs cannot be isomorphic. If they are equal, however, 2-WL has only failed to find a difference; this does not prove that the graphs are isomorphic \cite{cai1992optimal,grohe2017descriptive}.

Although the preceding steps were illustrated using 2-WL, the same procedure extends directly to general $k$-WL. A $k$-tuple has one coordinate-replacement neighbourhood for each of its $k$ positions, and its new colour is determined by its previous colour together with the $k$ corresponding colour multisets \cite{morris2019weisfeiler}.

\subsection{GNN and \texorpdfstring{$k$}{k}-GNN}

\subsubsection{Graph Neural Networks}
Before GNNs became common, graph learning mainly relied on graph
kernels or manually designed structural features. Scarselli et al.\
introduced an early GNN model in which every node repeatedly updates
its state using information from neighbouring nodes
\cite{scarselli2009graph}. Later work developed graph convolutions
\cite{bruna2014spectral,kipf2017gcn}, gated recurrent updates
\cite{li2016ggnn}, and neighbourhood sampling
\cite{hamilton2017graphsage}. Gilmer et al.\ described many of these
models through a common message-passing framework
\cite{gilmer2017neural}. GNNs have since been applied to tasks such as
molecular prediction, graph classification, and combinatorial
optimisation
\cite{duvenaud2015fingerprints,ying2018diffpool,toenshoff2021graph}.
A GNN stores a vector at every node. In each layer, a node receives
messages from its neighbours, combines these messages, and updates its
own vector. Let $\mathbf{h}^{(t)}_v$ be the vector of node $v$ after
layer $t$. A general message-passing layer can be written as
\cite{gilmer2017neural}
\begin{equation}
	\begin{aligned}
		\mathbf{m}^{(t)}_v
		&=\operatorname{AGG}^{(t)}
		\left(
		\left\{\!\left\{
		\operatorname{MSG}^{(t)}
		\bigl(
		\mathbf{h}^{(t-1)}_v,
		\mathbf{h}^{(t-1)}_u,
		\mathbf{e}_{uv}
		\bigr)
		:u\in N(v)
		\right\}\!\right\}
		\right), \\
		\mathbf{h}^{(t)}_v
		&=\operatorname{UPDATE}^{(t)}
		\bigl(
		\mathbf{h}^{(t-1)}_v,
		\mathbf{m}^{(t)}_v
		\bigr).
	\end{aligned}
	\label{eq:gnn-update}
\end{equation}
where $N(v)$ is the set of neighbours of $v$, and
$\mathbf{e}_{uv}$ is an optional edge feature. Since graph neighbours
have no fixed order, $\operatorname{AGG}$ must give the same result
for every ordering. Sum, mean, and maximum are common choices. The
update function may be an MLP, a gated unit, or a recurrent cell such
as an LSTM. After several layers, a node can receive information from
a larger part of the graph. For a graph-level task, a readout function
combines the final node vectors into one graph vector.

The same message and update functions are shared across all nodes.
This allows one model to process graphs of different sizes. In
RUN-CSP, for example, each node represents a variable and each edge
represents a binary constraint. An LSTM updates the state of every
variable over several iterations. A readout function then maps each
state to a probability distribution over the possible values of that
variable \cite{toenshoff2021graph}. In this way, message passing acts
as a learned iterative solver.
An ordinary message-passing GNN updates one node at a time. Its ability
to distinguish graph structures is closely related to the
one-dimensional Weisfeiler--Leman test (1-WL). The 1-WL test updates
each node colour from its previous colour and the multiset of colours
in its neighbourhood
\cite{shervashidze2011wl,grohe2017descriptive}. Morris et al.\ showed
that a broad class of message-passing GNNs cannot distinguish any pair
of graphs that 1-WL cannot distinguish. With suitable aggregation,
update functions, and parameters, a GNN can match 1-WL, but it cannot
generally exceed it \cite{morris2019weisfeiler}.

As discussed in Section~\ref{sec:one-wl} and illustrated by the
\(C_6\) and \(C_3\cup C_3\) example in
Figure~\ref{fig:counterexample_c6_c3}, standard message-passing GNNs can
inherit some of the structural limitations of 1-WL
\cite{xu2019powerful,morris2019weisfeiler}. Adding more message-passing
layers expands the receptive field but does not, by itself, overcome this
expressivity bound. Higher-order representations may address some of these
limitations, but whether they improve practical CSP solving remains an
empirical question.

\subsubsection{\texorpdfstring{$k$}{k}-Dimensional Graph Neural Networks}
The motivation for $k$-GNNs comes from the
$k$-dimensional Weisfeiler--Leman hierarchy. Standard $k$-WL assigns
colours to ordered tuples of $k$ vertices rather than to single
vertices. It can therefore describe relations among several vertices
at the same time
\cite{cai1992optimal,grohe2017descriptive}. Related higher-order ideas
were first used in graph kernels, including global--local WL kernels
\cite{morris2017glocal}. Morris et al.\ later turned this idea into a
trainable message-passing model called a $k$-GNN
\cite{morris2019weisfeiler}.

\begin{figure}[t]
	\centering
	\includegraphics[width=0.96\linewidth]
	{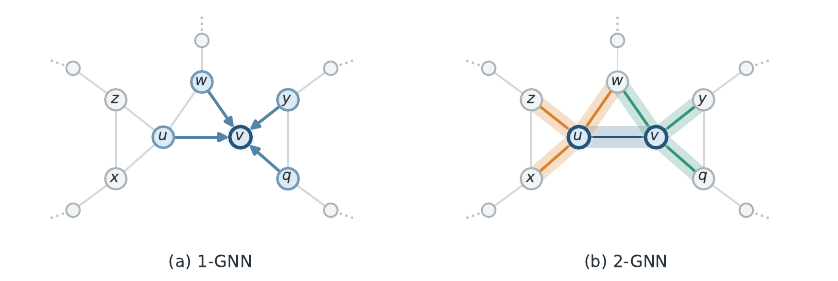}
	\caption{Vertex and pair neighbourhoods in the same graph.
		(a) A 1-GNN updates the target vertex $v$ using adjacent vertices.
		(b) A 2-GNN updates the target pair $S=\{u,v\}$ using pairs that
		share one vertex with $S$. Orange and green indicate whether the
		shared vertex is $u$ or $v$, respectively. Only selected pair
		neighbours are highlighted.}
	\label{fig:concrete-graph-neighbourhoods}
\end{figure}

For better scalability, the $k$-GNN proposed by Morris et al.\ uses
unordered sets of $k$ vertices rather than the ordered tuples used by
standard $k$-WL. Its theoretical counterpart is therefore a
\emph{set-based} version of $k$-WL
\cite{morris2019weisfeiler}. In this model, a 1-GNN stores one vector
for each vertex, a 2-GNN stores one vector for each unordered vertex
pair, and a 3-GNN stores one vector for each three-vertex set.
Let $S\in\binom{V}{k}$ be a set of $k$ vertices. Two $k$-sets are
neighbours when they share exactly $k-1$ vertices:
\begin{equation}
	N(S)=
	\left\{
	U\in\binom{V}{k}
	:
	|S\cap U|=k-1
	\right\}.
	\label{eq:kset-neighbourhood}
\end{equation}
Figure~\ref{fig:concrete-graph-neighbourhoods} shows the difference
between these two levels of message passing on the same graph. In
panel~(a), a 1-GNN updates the target vertex $v$ using its adjacent
vertices $u$, $w$, $y$, and $q$. In panel~(b), a 2-GNN instead
updates the target pair $S=\{u,v\}$ using neighbouring pairs that
share one vertex with $S$. The orange pairs share $u$, while the green
pairs share $v$. Only selected pair neighbours are highlighted to
keep the figure clear. A complete 2-GNN still represents every
unordered pair, including pairs whose vertices are not connected by
an edge.

For any neighbouring pair $U$ of $S$, the two sets differ by one
vertex. Their relation is called \emph{local} if these two non-shared
vertices are adjacent in the original graph. Otherwise, it is called
\emph{global}.

Local and global neighbours can use different parameters. One form of
the update is
\begin{equation}
	\mathbf{h}^{(t)}_S
	=\sigma\!\left(
	\mathbf{h}^{(t-1)}_S\mathbf{W}^{(t)}_0
	+\sum_{U\in N_L(S)}
	\mathbf{h}^{(t-1)}_U\mathbf{W}^{(t)}_L
	+\sum_{U\in N_G(S)}
	\mathbf{h}^{(t-1)}_U\mathbf{W}^{(t)}_G
	\right),
	\label{eq:kgnn-update}
\end{equation}
where $N_L(S)$ and $N_G(S)$ are the local and global
neighbourhoods of $S$. The separate weight matrices allow the model
to learn different roles for these two types of relation
\cite{morris2019weisfeiler}. A local $k$-GNN omits the global sum.
This reduces memory use and computation.
Morris et al.\ also proposed a hierarchical model. A $k$-set is
initialised from two sources: its own structural type and the learned
features of its $(k-1)$-subsets. For example, the initial feature of a
pair $\{u,v\}$ can include whether $u$ and $v$ are adjacent, their
labels, and the node features learned by a 1-GNN. A hierarchical
1-2-3-GNN passes information from node representations to pair
representations and then to three-vertex representations. For
graph-level prediction, the representations at each order are pooled.
The pooled vectors are concatenated and passed to the final MLP
\cite{morris2019weisfeiler}. The model can therefore learn from
several structural scales in one end-to-end system.
The main difference from an ordinary GNN is the unit of reasoning.
A 1-GNN must describe a pair or a small subgraph through separate
node vectors. A 2-GNN instead keeps a vector for the pair itself.
Pair relations and small subgraph structures are therefore directly
available to the model. This allows a $k$-GNN to distinguish some
structures that node-level message passing cannot distinguish.
The formal correspondence is with set-based $k$-WL, just as the
ordinary GNN is related to 1-WL \cite{morris2019weisfeiler}.

This extra expressive power has a cost. A graph with $|V|$ vertices
contains $\binom{|V|}{k}$ different $k$-sets, so memory and
computation grow quickly with $k$. In addition, no fixed value of
$k$ can distinguish every pair of non-isomorphic graphs
\cite{cai1992optimal}. Local neighbourhoods, sampling, or other
task-specific approximations are therefore often needed. A $k$-GNN
offers a clear trade-off: it gives stronger structural reasoning than
an ordinary GNN, but it is more expensive.

\section{Method}
\label{sec:method}

This section first introduces the original \runcsp{} model -- the baseline and the core part of our proposed model. Then our proposed extension, called TwoSet--RUN-CSP is presented. 

\subsection{RUN-CSP}
\label{sec:runcsp}
\runcsp{} treats message passing as a trainable communication process: variables exchange information through their constraints and gradually
produce a value assignment. The same recurrent update and output functions
are shared by all variables and reused at every iteration. However, a
relation-specific message function is learned for each relation in the fixed
constraint language \cite[Secs.~2--3]{toenshoff2021graph}.

\subsubsection{Constraint Graph and Recurrent States}
\label{sec:runcsp-states}

The input is represented as a relation-labelled constraint graph. That is, each
variable \(x\) is a node, while each binary constraint \(c=(x,y,R)\), functioning as an edge, connects two
variables and carries the relation \(R\), which specifies the allowed value
pairs. If \(R\) is asymmetric, the stored order of \(x\) and \(y\) must be
kept \cite[Secs.~2 and~3.1]{toenshoff2021graph}.

Every variable has a short-term state \(\bm{s}^{(t)}_x\) and a long-term
hidden state \(\bm{h}^{(t)}_x\). The short-term state is used to generate
messages and output probabilities. The hidden state stores recurrent memory during the iterations.
To avoid confusion with the order \(k\) of a higher-order GNN, the state
dimension is denoted by \(d_h\) here rather than by \(k\), as used in the
original paper.

At the start of a run, the short-term state is sampled from a standard normal
distribution and the hidden state is set to zero
\cite[Sec.~3.1 and Algorithm~1]{toenshoff2021graph}:

\begin{equation}
	\bm{s}^{(0)}_x
	\sim
	\mathcal{N}\!\left(
	\bm{0},
	\bm{I}_{d_h}
	\right),
	\qquad
	\bm{h}^{(0)}_x
	=
	\bm{0}.
	\label{eq:runcsp-initialisation}
\end{equation}

The initial state is random rather than learned. Repeated runs can therefore
follow different paths and produce different candidate assignments.

\subsubsection{Relation-Aware Recurrent Message Passing}
\label{sec:runcsp-message-passing}

For each constraint \(c=(x,y,R)\), \runcsp{} applies a linear message function
associated with relation \(R\). Using consistent iteration indices, the two
messages generated for the endpoints are
\cite[Eq.~(1)]{toenshoff2021graph}:

\begin{equation}
	\begin{bmatrix}
		\bm{m}^{(t)}_{c\rightarrow x}
		\\
		\bm{m}^{(t)}_{c\rightarrow y}
	\end{bmatrix}
	=
	S_R\!\left(
	\bm{s}^{(t-1)}_x,
	\bm{s}^{(t-1)}_y
	\right)
	=
	\bm{M}_R
	\begin{bmatrix}
		\bm{s}^{(t-1)}_x
		\\
		\bm{s}^{(t-1)}_y
	\end{bmatrix}.
	\label{eq:runcsp-message}
\end{equation}

Thus, a message depends on both endpoint states and on the constraint
relation. For a symmetric relation, the same smaller matrix is applied in
both endpoint orders. This removes dependence on an arbitrary edge order
while still allowing the two endpoint messages to differ
\cite[Sec.~3.1]{toenshoff2021graph}.

A variable may receive several messages. These messages are averaged and
passed to a shared LSTM, which updates both recurrent states. Let
\(\mathcal{C}(x)\) denote the multiset of constraints incident to \(x\). The
update is \cite[Eq.~(2) and Algorithm~1]{toenshoff2021graph}:

\begin{equation}
	\begin{aligned}
		\overline{\bm{m}}^{(t)}_x
		&=
		\frac{1}{\lvert\mathcal{C}(x)\rvert}
		\sum_{c\in\mathcal{C}(x)}
		\bm{m}^{(t)}_{c\rightarrow x},
		\\
		\left(
		\bm{h}^{(t)}_x,
		\bm{s}^{(t)}_x
		\right)
		&=
		\operatorname{LSTM}\!\left(
		\bm{h}^{(t-1)}_x,
		\bm{s}^{(t-1)}_x,
		\overline{\bm{m}}^{(t)}_x
		\right).
	\end{aligned}
	\label{eq:runcsp-update}
\end{equation}

The mean keeps the message scale more stable when node degrees differ. The
LSTM keeps information across iterations, so a variable does not make a new
decision from only the latest messages
\cite{hochreiter1997long,toenshoff2021graph}.

\begin{figure}[t]
	\centering
	\includegraphics[
	width=\linewidth
	]{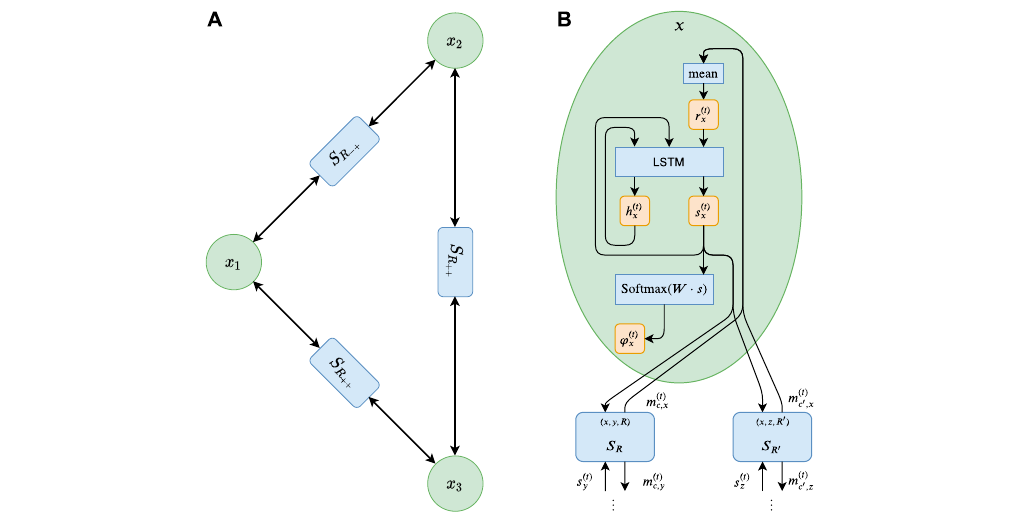}
	\caption[Original RUN-CSP architecture]{
		The original \runcsp{} constraint graph and recurrent update.
		Panel A shows relation-specific communication on the constraint
		graph. Panel B shows mean aggregation, the shared LSTM, the softmax
		readout, and the outgoing messages of one variable. Reproduced from
		Figure~2 of T\"onshoff et al.~\cite{toenshoff2021graph} under
		\href{https://creativecommons.org/licenses/by/4.0/}{CC BY 4.0}.
		The image was cropped only to remove the original caption.
	}
	\label{fig:runcsp-original-architecture}
\end{figure}

Figure~\ref{fig:runcsp-original-architecture} shows the same process at two
levels. Panel A gives the graph-level view. Panel B gives the node-level view.
One variable averages incoming messages, updates its recurrent states,
produces an assignment distribution, and sends new messages through its
constraints.

The relation matrices, LSTM, and readout weights are shared across nodes and
iterations. The number of trainable parameters therefore does not depend on
the number of variables. The same trained model can process instances with
different sizes and structures \cite[Sec.~3.1]{toenshoff2021graph}.

\subsubsection{Soft Assignment and Solution Search}
\label{sec:runcsp-readout}

After each iteration, a shared linear layer maps the current short-term state
to the domain size. A softmax then produces a probability distribution over
the possible values \cite[Sec.~3.1]{toenshoff2021graph}:

\begin{equation}
	\bm{\phi}^{(t)}(x)
	=
	\operatorname{softmax}\!\left(
	\bm{W}\bm{s}^{(t)}_x
	\right),
	\qquad
	\bm{W}
	\in
	\mathbb{R}^{\lvert D\rvert\times d_h}.
	\label{eq:runcsp-readout}
\end{equation}

A hard assignment selects the most probable value for every variable.
\runcsp{} creates a candidate after every iteration and keeps the candidate
with the best objective value \cite[Sec.~3.1]{toenshoff2021graph}:

\begin{equation}
	\begin{aligned}
		\alpha^{(t)}(x)
		&=
		\underset{a\in D}{\operatorname{arg\,max}}\;
		\phi^{(t)}_a(x),
		\\
		t^\star
		&\in
		\underset{1\leq t\leq T_{\mathrm{ev}}}
		{\operatorname{arg\,max}}\;
		\operatorname{score}\!\left(
		\alpha^{(t)}
		\right).
	\end{aligned}
	\label{eq:runcsp-hard-selection}
\end{equation}

The selected solution does not have to come from the final iteration. The
random initial state also allows several runs on the same instance. The best
candidate across all iterations and runs is retained. This is a stochastic
search with one shared model, not an average over separately trained models
\cite[Sec.~3.1]{toenshoff2021graph}.

\subsubsection{Unsupervised Training Objective}
\label{sec:runcsp-loss}

\runcsp{} is trained directly from the constraints and does not need optimal
assignments as labels. For each relation \(R\), let \(\bm{A}_R\) be its
characteristic matrix. If endpoint values are independently sampled from
their predicted distributions, the probability that a constraint is
satisfied is \cite[Eq.~(3)]{toenshoff2021graph}:

\begin{equation}
	\Pr_{\alpha\sim\bm{\phi}}
	\left[
	\bigl(
	\alpha(x),
	\alpha(y)
	\bigr)
	\in R
	\right]
	=
	\bm{\phi}(x)^{\mathsf{T}}
	\bm{A}_R
	\bm{\phi}(y),
	\qquad
	\left(\bm{A}_R\right)_{ij}
	=
	\mathbb{1}\!\left[(i,j)\in R\right].
	\label{eq:runcsp-satisfaction-probability}
\end{equation}

This probability gives a differentiable loss. For one iteration, \runcsp{}
minimises the average negative log-probability of satisfying the constraints
\cite[Eq.~(4)]{toenshoff2021graph}:

\begin{equation}
	\mathcal{L}_{\mathrm{CSP}}\!\left(
	\bm{\phi},
	I
	\right)
	=
	-\frac{1}{\lvert C\rvert}
	\sum_{(x,y,R)\in C}
	\log\!\left(
	\bm{\phi}(x)^{\mathsf{T}}
	\bm{A}_R
	\bm{\phi}(y)
	\right).
	\label{eq:runcsp-csp-loss}
\end{equation}

The loss is high when the endpoint distributions place little probability on
value pairs allowed by their relation. The sampling view is used to derive
the loss. Solution extraction still uses the hard assignment in
Equation~\ref{eq:runcsp-hard-selection}.

Training uses the outputs from all recurrent iterations. A discount factor
places more weight on later outputs while still providing a learning signal
at earlier iterations \cite[Eq.~(5)]{toenshoff2021graph}:

\begin{equation}
	\mathcal{L}_{\runcsp}
	=
	\sum_{t=1}^{T_{\mathrm{tr}}}
	\lambda^{\,T_{\mathrm{tr}}-t}
	\mathcal{L}_{\mathrm{CSP}}\!\left(
	\bm{\phi}^{(t)},
	I
	\right),
	\qquad
	0\leq\lambda\leq 1.
	\label{eq:runcsp-temporal-loss}
\end{equation}

\subsection{TwoSet--RUN-CSP}
\label{sec:twoset-runcsp}

TwoSet--RUN-CSP augments, rather than replaces, the original RUN-CSP solver.
It keeps the relation-specific variable branch and adds one recurrent state for
each pair of variables. The two information paths can be summarised as
\[
\underbrace{X\rightarrow X}_{\text{original RUN-CSP branch}}
\qquad\parallel\qquad
\underbrace{X\rightarrow P\rightarrow P\rightarrow X}_{\text{new pair branch}}.
\]
In each iteration, the endpoint variables first provide input to their pair
node. Overlapping pair nodes then exchange local or sampled global messages,
and the updated pair states are returned to their endpoint variables. This
feedback is combined with the original RUN-CSP constraint messages before the
variable states are updated. The final assignment is still produced from the
variable readout. A separate pair readout is used only to train the new branch.

The design is inspired by the set-based 2-GNN of
\cite{morris2019weisfeiler}, because it maintains a representation for every
two-element variable set. However, it is a task-specific recurrent extension
of RUN-CSP rather than a direct implementation of the original 2-GNN.

\subsubsection{Graph Construction}
\label{sec:twoset-graph}

Let the variables of a CSP instance be
\(X=\{x_1,\ldots,x_n\}\). The original RUN-CSP graph is retained: every
variable is a node, and every binary constraint provides a relation-specific
communication link between its two variables. The augmented graph also creates
one pair node for every index combination \(i<j\):
\begin{equation}
	P=\left\{p_{ij}=\{x_i,x_j\}\mid 1\leq i<j\leq n\right\},
	\qquad |P|=\binom{n}{2}.
	\label{eq:twoset-pairs}
\end{equation}
Each pair node is connected to its two endpoint variables. The endpoints are
stored in the index order \(i<j\) and are treated as the first and second
endpoints in the role-specific computations introduced later. Pair nodes are
created whether or not their two variables are joined by a direct constraint.

Two distinct pair nodes are pair neighbours when they share exactly one
variable:
\begin{equation}
	p\sim q \quad\Longleftrightarrow\quad |p\cap q|=1.
	\label{eq:twoset-overlap}
\end{equation}
For example, \(p_{ij}=\{x_i,x_j\}\) and
\(p_{ik}=\{x_i,x_k\}\) share \(x_i\). Their connection is called
\emph{local} if the two non-shared variables \(x_j\) and \(x_k\) occur
together in an original binary constraint. Otherwise, it is called
\emph{global}. Local and global messages use different learnable functions so
that the model can treat these two cases differently.

\begin{figure}[H]
	\centering
	\includegraphics[width=0.88\textwidth]
	{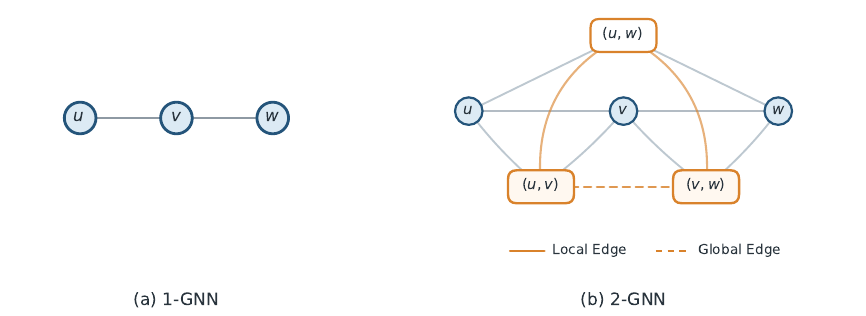}
	\caption{Graph construction in TwoSet--RUN-CSP. Panel (a) shows the
		original variable graph. Panel (b) retains this graph and adds one node
		for every variable pair. Grey links connect each pair node to its two
		endpoint variables. Dashed orange lines show local pair-to-pair
		connections, while the solid orange line shows a global pair-to-pair
		connection.}
	\label{fig:twoset-graph-construction}
\end{figure}

Figure~\ref{fig:twoset-graph-construction} illustrates this construction using
the path \(u-v-w\). The three pair nodes represent
\(p_{uv}=\{u,v\}\), \(p_{uw}=\{u,w\}\), and
\(p_{vw}=\{v,w\}\). The connections from \(p_{uw}\) to the other two
pair nodes are local because their non-shared variables are adjacent in the
original graph. In contrast, the connection between \(p_{uv}\) and
\(p_{vw}\) is global because \(u\) and \(w\) are not adjacent.

This construction adds \(\binom{n}{2}\) pair nodes, so the pair states require
\(O(n^2)\) memory. A complete pair graph is more expensive because each pair
overlaps with \(2(n-2)\) other pairs. When both message directions are
represented separately, the total number of directed pair-to-pair edges is
\begin{equation}
	|P|\,2(n-2)=n(n-1)(n-2)=O(n^3).
	\label{eq:twoset-edge-complexity}
\end{equation}
To reduce this cost, all directed local edges are retained, while at most
\(K\) outgoing global edges are sampled for each source pair. The sampled edge
list is constructed once for a forward pass and remains fixed across its
recurrent iterations. The task-specific values of \(K\) are reported in the
experimental configuration.

For the Boolean tasks considered in this study, each pair node also receives a
fixed nine-dimensional feature vector computed from the original constraint
graph:
\begin{equation}
	\begin{split}
		f_{ij}=[\,&e_{ij},\widetilde{\delta}_i,
		\widetilde{\delta}_j,\widetilde{c}_{ij},
		\widetilde{n}_{ij},\widetilde{c}^{\mathrm{OR}}_{ij},
		\widetilde{c}^{\mathrm{IMPL}}_{i\rightarrow j},
		\widetilde{c}^{\mathrm{IMPL}}_{j\rightarrow i},
		\widetilde{c}^{\mathrm{NAND}}_{ij}\,]\in\mathbb{R}^{9}.
	\end{split}
	\label{eq:twoset-features}
\end{equation}
Here, \(e_{ij}\) indicates whether at least one constraint exists between the
two variables, \(\delta_i\) and \(\delta_j\) are their degrees,
\(c_{ij}\) is the number of constraints on the pair, and \(n_{ij}\) is the
number of common neighbours. The final four entries count the OR, the two
directed implication, and the NAND relations on the pair. A relation slot is
zero when it is not used by the current task.

The tilde denotes batch-level normalisation. Let \(\Delta_B\) be the largest
variable degree in the merged batch, \(C_B\) the largest constraint count on
any pair, and \(H_B=\max_{g\in B}(|X_g|-2)\). The main structural terms are
normalised as
\begin{equation}
	\widetilde{\delta}_i=
	\frac{\delta_i}{\max(\Delta_B,1)},
	\qquad
	\widetilde{c}_{ij}=
	\frac{c_{ij}}{\max(C_B,1)},
	\qquad
	\widetilde{n}_{ij}=
	\frac{n_{ij}}{\max(H_B,1)}.
	\label{eq:twoset-normalisation}
\end{equation}
The four relation counts use the same denominator
\(\max(C_B,1)\) as \(c_{ij}\). The vector \(f_{ij}\) is computed once when
the augmented graph is built and remains fixed throughout the recurrent
iterations.

\subsubsection{Coupled Recurrent Update}
\label{sec:twoset-update}

Let \(d_x\) be the variable-state dimension, \(d_p\) the pair-state
dimension, \(d_f=9\) the pair-feature dimension, and \(d=|D|\) the domain
size. Every variable maintains states
\(s_i^{(t)},h_i^{(t)}\in\mathbb{R}^{d_x}\), and every pair maintains states
\(s_{ij}^{(t)},h_{ij}^{(t)}\in\mathbb{R}^{d_p}\). The same parameters are
shared across all variables or pairs of the same type and across all recurrent
iterations.

One iteration has two coupled stages. First, the pair states are updated from
their endpoints and their local or sampled global pair neighbours. Second, the
updated pair states are returned to the variables and combined with the
original relation-specific RUN-CSP messages. This pair-first order allows the
new pair information produced at iteration \(t\) to affect the variable
readout from the same iteration.

\begin{landscape}
	\begin{figure}[p]
		\centering
		\includegraphics[width=0.96\linewidth]
		{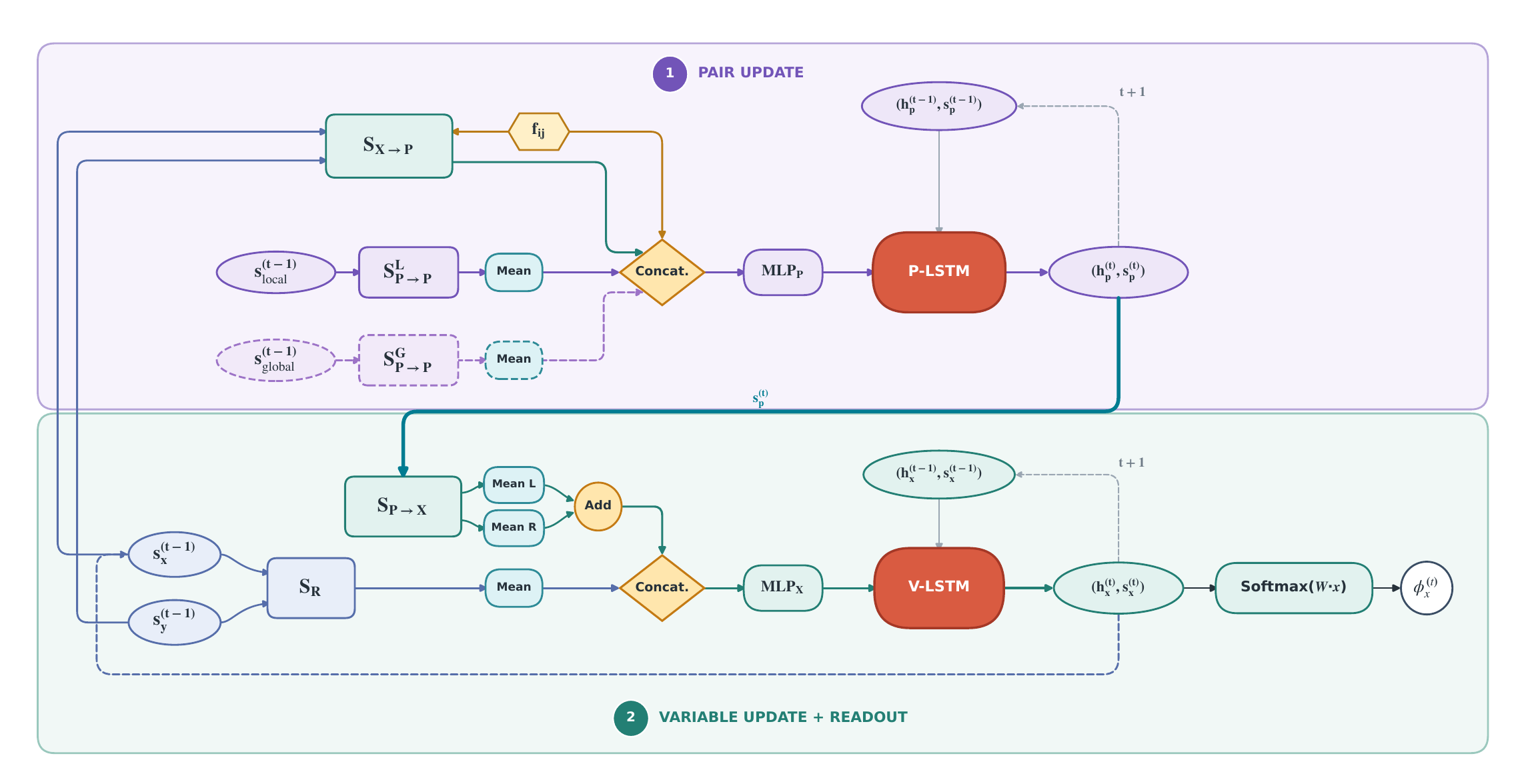}
		\caption{One recurrent iteration of TwoSet--RUN-CSP. The upper panel
			updates the pair state. The lower panel sends the updated pair state back
			to the variables, combines it with the original RUN-CSP constraint
			message, and updates the variable state. Blue shows the original
			constraint path, purple shows the pair path, and teal shows communication
			between variables and pairs. The dashed purple branch represents sampled
			global pair messages.}
		\label{fig:twoset-architecture}
	\end{figure}
\end{landscape}

Figure~\ref{fig:twoset-architecture} shows this process for one recurrent
iteration. Starting from the variable and pair states at iteration \(t-1\),
the model first computes the pair messages and updates the pair states. The
updated pair states are then sent to their endpoint variables. This feedback
is combined with the original constraint messages, after which the variable
states are updated and used to produce the assignment distributions for
iteration \(t\).

For clarity, the figure omits the LayerNorm operations, the \(f_{ij}\) input
to the pair-to-variable functions, and the training-only pair readout. These
components are defined in the equations below.

The equations below define each stage of this recurrent update in more detail.

\paragraph{Pair-state initialisation.}
The variable states use the random initialisation of RUN-CSP. The initial pair
state is produced from its two endpoint states and its fixed pair features:
\begin{equation}
	s_{ij}^{(0)}=\operatorname{MLP}_{\mathrm{init}}
	\left(s_i^{(0)}\Vert s_j^{(0)}\Vert f_{ij}\right),
	\qquad h_{ij}^{(0)}=0,
	\label{eq:twoset-pair-init}
\end{equation}
where \(\Vert\) denotes concatenation. Pair nodes receive no separate random
noise; their initial differences come from the randomly initialised variable
states and from \(f_{ij}\).

\paragraph{Pair-state update.}
Let \(N_L(p_{ij})\) and \(N_G(p_{ij})\) be the incoming local and sampled
global neighbours of \(p_{ij}\). The three pair inputs are
\begin{align}
	a_{ij,X}^{(t)}
	&=S_{X\rightarrow P}
	\left(s_i^{(t-1)}\Vert s_j^{(t-1)}\Vert f_{ij}\right),
	\label{eq:twoset-x-to-p}\\
	a_{ij,L}^{(t)}
	&=\underset{q\in N_L(p_{ij})}{\operatorname{mean}}
	S_{P\rightarrow P}^{\mathrm{loc}}\left(s_q^{(t-1)}\right),
	\label{eq:twoset-local-msg}\\
	a_{ij,G}^{(t)}
	&=\underset{q\in N_G(p_{ij})}{\operatorname{mean}}
	S_{P\rightarrow P}^{\mathrm{glob}}\left(s_q^{(t-1)}\right).
	\label{eq:twoset-global-msg}
\end{align}
Local and global messages are encoded and averaged separately. If either
neighbour set is empty, its mean is replaced by a zero vector. The three inputs
and the fixed pair features are merged before the pair LSTM is updated:
\begin{align}
	u_{ij}^{(t)}
	&=\operatorname{LayerNorm}
	\left[
	\operatorname{MLP}_{P}
	\left(a_{ij,X}^{(t)}\Vert a_{ij,L}^{(t)}
	\Vert a_{ij,G}^{(t)}\Vert f_{ij}\right)
	\right],
	\label{eq:twoset-pair-merge}\\
	\left(h_{ij}^{(t)},s_{ij}^{(t)}\right)
	&=\operatorname{P\text{-}LSTM}
	\left(h_{ij}^{(t-1)},s_{ij}^{(t-1)},u_{ij}^{(t)}\right).
	\label{eq:twoset-pair-lstm}
\end{align}

\paragraph{Pair-to-variable feedback.}
The updated pair state is sent to both of its endpoints. The first and second
stored endpoint roles use separate functions:
\begin{align}
	b_{ij\rightarrow i}^{(t)}
	&=S_{P\rightarrow X}^{(1)}
	\left(s_{ij}^{(t)}\Vert f_{ij}\right),
	\label{eq:twoset-p-to-x-first}\\
	b_{ij\rightarrow j}^{(t)}
	&=S_{P\rightarrow X}^{(2)}
	\left(s_{ij}^{(t)}\Vert f_{ij}\right).
	\label{eq:twoset-p-to-x-second}
\end{align}
For variable \(x_i\), messages from the two stored roles are averaged
separately and then added:
\begin{equation}
	b_{i,P}^{(t)}=
	\underset{j>i}{\operatorname{mean}}
	b_{ij\rightarrow i}^{(t)}
	+
	\underset{j<i}{\operatorname{mean}}
	b_{ji\rightarrow i}^{(t)}.
	\label{eq:twoset-pair-feedback}
\end{equation}
An empty role group again contributes a zero vector.

\paragraph{Variable-state update.}
In parallel, the original RUN-CSP branch computes relation-specific
constraint messages from the states at iteration \(t-1\) and averages them.
Let \(m_{i,C}^{(t)}\) denote this mean. It is combined with the pair feedback as
\begin{align}
	v_i^{(t)}
	&=\operatorname{LayerNorm}
	\left[
	\operatorname{MLP}_{X}
	\left(m_{i,C}^{(t)}\Vert b_{i,P}^{(t)}\right)
	\right],
	\label{eq:twoset-variable-merge}\\
	\left(h_i^{(t)},s_i^{(t)}\right)
	&=\operatorname{V\text{-}LSTM}
	\left(h_i^{(t-1)},s_i^{(t-1)},v_i^{(t)}\right).
	\label{eq:twoset-variable-lstm}
\end{align}
The new pair and variable states are reused at iteration \(t+1\).

Table~\ref{tab:twoset-modules} gives the exact implementation of the trainable
modules. Here, \(\operatorname{Linear}(a,b)\) denotes a linear map from
dimension \(a\) to dimension \(b\).
\newcommand{\ModuleColumnWidth}{0.25\textwidth}
\newcommand{\StructureColumnWidth}{0.45\textwidth}

\renewcommand{\arraystretch}{1.3}
\begin{table}[H]
	\centering
	\scriptsize
	\caption{Implementation of the feed-forward modules in TwoSet--RUN-CSP.}
	\label{tab:twoset-modules}
	
	\begin{tabular}{@{}
			>{\centering\arraybackslash}p{\ModuleColumnWidth}
			>{\raggedright\arraybackslash}p{\StructureColumnWidth}
			@{}}
		\toprule
		
		Module &
		\multicolumn{1}{c}{Structure} \\
		
		\midrule
		
		\(\operatorname{MLP}_{\mathrm{init}}\) &
		\(\operatorname{Linear}(2d_x+9,d_p)
		\rightarrow \operatorname{ReLU}
		\rightarrow \operatorname{Linear}(d_p,d_p)\) \\
		
		\(S_{X\rightarrow P}\) &
		\(\operatorname{Linear}(2d_x+9,d_p)
		\rightarrow \operatorname{ReLU}
		\rightarrow \operatorname{Linear}(d_p,d_p)\) \\
		
		\(S_{P\rightarrow P}^{\mathrm{loc}}\),
		\(S_{P\rightarrow P}^{\mathrm{glob}}\) &
		\(\operatorname{Linear}(d_p,d_p)
		\rightarrow \operatorname{ReLU}
		\rightarrow \operatorname{Linear}(d_p,d_p)\) \\
		
		\(\operatorname{MLP}_{P}\) &
		\(\operatorname{Linear}(3d_p+9,d_p)
		\rightarrow \operatorname{ReLU}
		\rightarrow \operatorname{Linear}(d_p,d_p)\) \\
		
		\(S_{P\rightarrow X}^{(1)}\),
		\(S_{P\rightarrow X}^{(2)}\) &
		\(\operatorname{Linear}(d_p+9,d_x)
		\rightarrow \operatorname{ReLU}
		\rightarrow \operatorname{Linear}(d_x,d_x)\) \\
		
		\(\operatorname{MLP}_{X}\) &
		\(\operatorname{Linear}(2d_x,d_x)
		\rightarrow \operatorname{ReLU}
		\rightarrow \operatorname{Linear}(d_x,d_x)\) \\
		
		\bottomrule
	\end{tabular}
\end{table}

Every module denoted by \(S\) or MLP therefore contains two biased linear
layers, with one ReLU between them and no activation after the second layer.
Although \(\operatorname{MLP}_{\mathrm{init}}\) and
\(S_{X\rightarrow P}\) have the same structure, they use separate parameters.
The local and global \(S_{P\rightarrow P}\) functions also use separate
parameters, as do the first- and second-endpoint
\(S_{P\rightarrow X}\) functions.

Each named module is shared across all nodes of its corresponding type.
Except for \(\operatorname{MLP}_{\mathrm{init}}\), which is used only for
initialisation, the same parameters are reused at every recurrent iteration.
As defined above, both the pair and variable updates apply LayerNorm before an
LSTMCell. The LayerNorm scale and bias are learnable, and both LSTMCells use
their standard learnable biases. The variable and pair readout layers are
defined in the following subsection.

The implementation uses no dropout, attention, Transformer block, explicit
residual connection, or additional gated-fusion module.

\subsubsection{Solution Readout and Training Objective}
\label{sec:twoset-training}

After the variable update, a shared bias-free linear layer and softmax produce
one distribution over the domain for each variable:
\begin{equation}
	\phi_i^{(t)}=\operatorname{softmax}\left(W_Xs_i^{(t)}\right),
	\qquad W_X\in\mathbb{R}^{d\times d_x}.
	\label{eq:twoset-variable-readout}
\end{equation}
A hard candidate assigns each variable its most probable value. As in
RUN-CSP, a candidate is produced after every recurrent iteration, and the best
candidate across all iterations and random attempts is retained. For MaxIS,
candidates are repaired into valid independent sets before comparison, following
the same post-processing principle used by RUN-CSP.

During training, every pair state also produces a joint distribution over the
\(d^2\) possible endpoint values:
\begin{equation}
	q_{ij}^{(t)}=
	\operatorname{reshape}_{d\times d}
	\left[
	\operatorname{softmax}\left(W_Ps_{ij}^{(t)}\right)
	\right],
	\qquad W_P\in\mathbb{R}^{d^2\times d_p}.
	\label{eq:twoset-pair-readout}
\end{equation}
The entry \(q_{ij}^{(t)}(a,b)\) is the predicted probability that
\(x_i=a\) and \(x_j=b\). This readout gives the pair branch a direct
task-related training signal. It is not used to construct the final solution;
final candidates always come from the variable distributions
\(\phi_i^{(t)}\).

The main variable loss is the original unsupervised RUN-CSP objective. For
iteration \(t\), it is
\begin{equation}
	\mathcal{L}_{\mathrm{var}}^{(t)}
	=-\frac{1}{|C|}
	\sum_{(x_r,x_s,R)\in C}
	\log\left[
	\left(\phi_r^{(t)}\right)^{\!T}
	A_R\phi_s^{(t)}
	\right],
	\label{eq:twoset-variable-loss}
\end{equation}
where \(A_R\) is the characteristic matrix of relation \(R\).

The auxiliary pair loss applies the same constraint test directly to the pair
distribution. For a constraint \(c=(x_r,x_s,R)\), let \(p_{ij}\) be the
stored pair with \(i=\min(r,s)\) and \(j=\max(r,s)\). Let \(R_c^{\star}\)
denote the same relation written in this stored endpoint order. The probability
assigned by the pair readout to satisfying \(c\) is
\begin{equation}
	\pi_{c,P}^{(t)}=
	\sum_{(a,b)\in R_c^{\star}}q_{ij}^{(t)}(a,b),
	\label{eq:twoset-pair-satisfaction}
\end{equation}
and the pair constraint loss is
\begin{equation}
	\mathcal{L}_{\mathrm{pair}}^{(t)}
	=-\frac{1}{|C|}\sum_{c\in C}\log\pi_{c,P}^{(t)}.
	\label{eq:twoset-pair-loss}
\end{equation}
Only original constraints contribute to this loss. Pair nodes without a direct
constraint still take part in message passing but do not create extra
constraint-loss terms.

The variable and pair readouts describe the same endpoint variables. A
consistency term therefore encourages the two marginals of each selected pair
distribution to agree with the corresponding variable distributions:
\begin{equation}
	\begin{split}
		\mathcal{L}_{\mathrm{cons}}^{(t)}
		=\underset{p_{ij}\in P_{\mathrm{cons}}}{\operatorname{mean}}
		\Bigg[\,&
		\left\|\sum_b q_{ij}^{(t)}(\cdot,b)-\phi_i^{(t)}\right\|_2^2\\
		&+\left\|\sum_a q_{ij}^{(t)}(a,\cdot)-\phi_j^{(t)}\right\|_2^2
		\Bigg].
	\end{split}
	\label{eq:twoset-consistency-loss}
\end{equation}
Here, \(P_{\mathrm{cons}}\subseteq P\) is the full or sampled set of pair
nodes used for this term. This sampling is separate from the sampling of global
pair-to-pair message edges.

The two constraint losses are combined as
\begin{equation}
	\mathcal{L}_{\mathrm{constraint}}^{(t)}
	=\mathcal{L}_{\mathrm{var}}^{(t)}
	+\gamma_{\mathrm{pair}}\mathcal{L}_{\mathrm{pair}}^{(t)},
	\label{eq:twoset-constraint-loss}
\end{equation}
where \(\gamma_{\mathrm{pair}}\) controls the auxiliary pair contribution.
For Max-2SAT and MaxCut, this is combined directly with the consistency term.
MaxIS also needs a size objective, because selecting no vertices satisfies all
independence constraints but gives an empty independent set. The loss for one
iteration is therefore
\begin{equation}
	\mathcal{L}_t=
	\begin{cases}
		\mathcal{L}_{\mathrm{constraint}}^{(t)}
		+\beta\mathcal{L}_{\mathrm{cons}}^{(t)},
		& \text{Max-2SAT and MaxCut},\\[2mm]
		\left(\kappa+\mathcal{L}_{\mathrm{constraint}}^{(t)}\right)
		\left(1+\mathcal{L}_{\mathrm{size}}^{(t)}
		+\beta\mathcal{L}_{\mathrm{cons}}^{(t)}\right),
		& \text{MaxIS},
	\end{cases}
	\label{eq:twoset-task-loss}
\end{equation}
with
\begin{equation}
	\mathcal{L}_{\mathrm{size}}^{(t)}
	=1-\frac{1}{n}\sum_{i=1}^{n}\phi_i^{(t)}(1).
	\label{eq:twoset-size-loss}
\end{equation}
Here, value \(1\) means that a vertex is selected. Reducing the size loss
therefore encourages larger independent sets. The parameters \(\beta\) and
\(\kappa\) control the consistency and MaxIS size terms, respectively.

Finally, as in RUN-CSP, the losses from all recurrent iterations are combined
using a temporal discount factor:
\begin{equation}
	\mathcal{L}=\sum_{t=1}^{T}\lambda^{T-t}\mathcal{L}_t,
	\qquad 0\leq\lambda\leq 1.
	\label{eq:twoset-temporal-loss}
\end{equation}
The loss weights, state dimensions, consistency-pair settings, and global-edge
budgets are reported in the Experiments section.

In summary, the recurrent pair states and their feedback to the variable branch
remain active during both training and inference. The pair readout
\(q_{ij}^{(t)}\), the pair constraint loss, and the consistency loss are
training-only components. They help train the pair branch, but they do not
produce the reported assignment. Final candidates are always decoded from
\(\phi^{(t)}\) and evaluated using the original task objective.

\section{Experiments}
\label{sec:experiments}

This section compares the proposed higher-order extension with the
reimplemented \RUNCSP\ baseline. Here we first introduce the datasets used and their sources. Then we verify whether the reimplemented baseline recovers the
results reported in the original paper, compare the training and inference
settings, and finally present the results on the three retained tasks.

\subsection{Datasets}
\label{subsec:datasets}

Following \RUNCSP, the experiments use separate datasets for training and
inference~\cite{toenshoff2021graph}. The models are trained on relatively small instances and then evaluated on separate, generally larger instances. This setting evaluates whether a trained model can be applied to instances of different sizes without retraining. The archived instance files used in this study were obtained from the
\texttt{data} directory of the official \RUNCSP\ repository
\cite{toenshoffRUNCSPrepo}. The original paper is cited for dataset construction
and evaluation protocols, while the original sources of externally developed
benchmarks are cited separately below.

The baseline and the proposed model use the same training datasets. Each dataset contains 4,000 instances. The models are trained without optimal solutions or solution labels -- all the experiments are unsupervised.

\begin{table}[H]
	\centering
	\small
	\renewcommand{\arraystretch}{0.9}
	\caption{Training datasets used for the three retained tasks.}
	\label{tab:training-datasets}
	\begin{tabular}{@{}ccc@{}}
		\toprule
		Task & Dataset & Instances \\
		\midrule
		Max-2SAT & \texttt{2SAT\_100\_Train} & 4,000 \\
		MaxCut & \texttt{Max\_Cut\_Train} & 4,000 \\
		MaxIS & \texttt{IS\_100\_Train} & 4,000 \\
		\bottomrule
	\end{tabular}
\end{table}

At inference time, the datasets used in this study are listed in
Table~\ref{tab:evaluation-datasets}. For the main comparison, the baseline
and the proposed model use the same instance files in the same order, so their
results can be compared instance by instance. GSET and hard 3-COL are used
only to validate the reimplemented baseline. The remaining datasets are used
in the main model comparison.
\begin{table}[H]
	\centering
	\small
	\renewcommand{\arraystretch}{0.9}
	\caption{Evaluation datasets used in this study.}
	\label{tab:evaluation-datasets}
	\begin{tabular}{
			@{}
			>{\centering\arraybackslash}p{0.17\textwidth}
			>{\centering\arraybackslash}p{0.4\textwidth}
			>{\centering\arraybackslash}m{0.12\textwidth}
			@{}
		}
		\toprule
		Task & Dataset & Instances \\
		\midrule
		Max-2SAT & \texttt{2SAT\_800\_Eval} & 5,100 \\
		Max-2SAT & \texttt{Spinglass\_2SAT} & 5 \\
		\addlinespace
		
		MaxCut & Regular MaxCut & \(5\times1{,}000\) \\
		MaxCut & GSET & 6 \\
		\addlinespace
		
		3-COL & Hard 3-COL & \(6\times1{,}000\) \\
		\addlinespace
		
		MaxIS & MaxIS evaluation sets & \(4\times5{,}100\) \\
		\bottomrule
	\end{tabular}
\end{table}

\subsubsection{Max-2SAT}

The training set used in Max-2SAT task contains 4,000 formulas in total. Each formula is generated with nominally 100 variables, and the number of binary clauses is sampled uniformly from 100 to 600~\cite[Sec.~4.1.1]{toenshoff2021graph}, meaning that the generated graph is from sparse to dense. The actual archived files contain 98--100 represented variables, with a mean of 99.9845, and 100--590 clauses. A nominal variable may not appear in any sampled clause, so a small number of headers contain fewer than 100 represented variables.

For the evaluation we actually use two separate sets. First one is the random evaluation set using approximately 800 variables. The clause-to-variable ratio increases from 1.0 to 6.0 in steps of 0.1. Each ratio contains 100 formulas, giving 5,100 formulas in total \cite[Sec.~4.1.1]{toenshoff2021graph}.

Another one is the structured evaluation which uses five Spinglass formulas, from
\texttt{t3pm3} to \texttt{t7pm3}. They come from the unweighted track of the 2016 Max-SAT Evaluation and are based on the Ising spin-glass problem. The dataset and problem sources should therefore be cited directly \cite{argelich2016maxsat,desimone1995exact,heras2008maxsat}. The selection of these five instances and the evaluation setting follow \RUNCSP{}~\cite[Sec.~4.1.2]{toenshoff2021graph}. The formulas contain 27--343 variables and 162--2,058 clauses.

\subsubsection{MaxCut}

The MaxCut training set contains 4,000 random Erd\H{o}s--R\'enyi graphs. Each
graph has 100 vertices, and the number of edges is sampled uniformly from 100
to 2,000 -- also from sparse to dense\cite[Sec.~4.2.1]{toenshoff2021graph}. The actual archived files contain 100--1,999 edges.

The main evaluation data are 500-vertex random regular graphs, 5 times larger than the training set. The node's degree is set to have \(d\in\{3,5,10,15,20\}\), and each degree has 1,000 graphs. Yao et al.\ first used this setting to study GNN performance on random MaxCut \cite{yao2019experimental}, but they trained different model for each degree. \RUNCSP\ later used the same setting for comparison \cite[Sec.~4.2.1]{toenshoff2021graph}, while using the same model for all the degrees. This also indicates that both \RUNCSP\ and our proposed model have a generalizability. If \(z\) is the cut size, the reported
measure is
\begin{equation}
	P(z)=\frac{z/n-d/4}{\sqrt{d/4}},
	\label{eq:maxcut-p-score-baseline}
\end{equation}
where a larger value is better~\cite{yao2019experimental}. We use \(P(z)\) instead of direct \(z\) to measure because graph with larger \(d\) which contains more edges will apparently have larger \(z\), making it hard to compare the performance objectively among graphs.

\subsubsection{Maximum independent set}

The MaxIS training set contains 4,000 random Erd\H{o}s--R\'enyi graphs. Each
graph has 100 vertices, and its number of edges is sampled uniformly from 100
to 600. The actual archived files used in this study contain 100--590 edges. The \RUNCSP\ authors generated this training set, so the exact generation setting is cited from the \RUNCSP\ paper \cite[Sec.~4.4.1]{toenshoff2021graph}.

The evaluation data contain graphs with 100, 400, 800, and 1,600 vertices. At
each size, the average degree increases from 2.0 to 12.0 in steps of 0.2. This
gives 51 density groups, with 100 random graphs in each group. There are 5,100
graphs at each size and 20,400 graphs in total
\cite[Sec.~4.4.1]{toenshoff2021graph}. This design can show how a model trained on
100-vertex graphs behaves on larger graphs.

\subsubsection{Data used only for baseline validation}

GSET is a standard MaxCut benchmark collected by Ye~\cite{ye2003gset}.
\RUNCSP\ selects the six unweighted graphs G14, G15, G22, G49, G50, and G55
\cite[Sec.~4.2.2]{toenshoff2021graph}. These G-numbers are only
instance identifiers and do not indicate the graphs' features. Table~\ref{tab:gset-graph-types} summarises the six graphs. In this study, they are used only to validate the reproduced baseline.

\begin{table}[h]
	\centering
	\small
	\caption{The three types of GSET graphs selected by \RUNCSP\
		\cite[Sec.~4.2.2]{toenshoff2021graph}.}
	\label{tab:gset-graph-types}
	
	\setlength{\tabcolsep}{5pt}
	\renewcommand{\arraystretch}{1.20}
	
	\begin{tabular}{
			@{}
			>{\centering\arraybackslash}m{0.22\textwidth}
			>{\centering\arraybackslash}m{0.48\textwidth}
			@{}
		}
		\toprule
		Selected Graphs
		& Graph type \\
		\midrule
		G14, G15
		& Decaying-connectivity random graphs \\
		\addlinespace
		G22, G55
		& Erdős--Rényi random graphs \\
		\addlinespace
		G49, G50
		& 4-regular toroidal graphs \\
		\bottomrule
	\end{tabular}
\end{table}
The six instances cover three graph classes. G14 and G15 are random graphs
in which the connectivity gradually decreases from vertex \(1\) to vertex
\(n\). G22 and G55 are Erd\H{o}s--R\'enyi graphs generated using a uniform
edge probability. G49 and G50 are 4-regular toroidal graphs, meaning that
every vertex has degree four and the graph follows a toroidal topology.
Thus, the selected instances test the baseline on several different graph
structures rather than on only one random graph family
\cite[Sec.~4.2.2]{toenshoff2021graph}. They are not used in the formal proposed-model comparison for hardware limit.

The hard 3-COL graphs are similar to the difficult random colouring instances
described by Lemos et al.~\cite{lemos2019graph}. The exact generation and evaluation procedure used here follows the \RUNCSP\ paper
\cite[Sec.~4.3.1]{toenshoff2021graph}. The data contain six graph sizes: 50, 100,
150, 200, 300, and 400 vertices. Each size contains 1,000 hard positive
graphs. These graphs are used only for baseline validation; 3-COL is not part
of the main results.

\subsection{Baseline reimplementation and validation}
\label{subsec:baseline-reproduction}
The original \RUNCSP\ implementation depends on \texttt{tensorflow-gpu==1.15.2}. This version uses an old CUDA environment and does not directly support modern GPUs such as the NVIDIA A100 with the Ampere architecture or the RTX 5060 Ti with
the Blackwell architecture. Newer TensorFlow versions support these GPUs, but native Windows GPU support ended after TensorFlow 2.10, so recent versions normally require Linux or WSL(Windows Subsystem for Linux). TensorFlow 2.x also changed many APIs and its execution model. Therefore, the original TensorFlow 1.x code cannot be updated by simply changing the TensorFlow version and would require
substantial rewriting and testing.

The baseline was therefore reimplemented in PyTorch. Here we only check whether the reimplemented baseline recovers the reported result scale on the same benchmarks and metrics~\cite{toenshoff2021graph}. Table \ref{tab:baseline-reproduction} gives all available numerical
comparisons. In every row, \(\Delta\) is the PyTorch result minus the result in
the original paper. A lower number of unsatisfied clauses is better, while a
larger \(P(z)\), cut size, or 3-COL success rate is better. For random MaxIS,
the paper gives only density-specific curves. It does not publish the same
aggregate values used in this table, so an exact numerical difference cannot
be calculated.

\scriptsize
\begin{longtable}{@{}p{0.10\textwidth}p{0.135\textwidth}p{0.165\textwidth} 
		p{0.175\textwidth}p{0.19\textwidth}p{0.095\textwidth}@{}}
	\caption{Comparison between the PyTorch baseline and the original \RUNCSP\
		results~\cite[Sec.~4]{toenshoff2021graph}.}
	\label{tab:baseline-reproduction}\\
	\toprule
	Task & Test item & Metric & Original paper & PyTorch version & \(\Delta\) \\
	\midrule
	\endfirsthead
	\toprule
	Task & Test item & Metric & Original paper & PyTorch version & \(\Delta\) \\
	\midrule
	\endhead
	\bottomrule
	\endfoot
	\multicolumn{6}{@{}l}{\textit{Spinglass Max-2SAT}}\\
	Max-2SAT & \texttt{t3pm3} & Unsatisfied clauses & 17 & 17 & 0 \\
	Max-2SAT & \texttt{t4pm3} & Unsatisfied clauses & 40 & 38 & \(-2\) \\
	Max-2SAT & \texttt{t5pm3} & Unsatisfied clauses & 78 & 78 & 0 \\
	Max-2SAT & \texttt{t6pm3} & Unsatisfied clauses & 136 & 138 & \(+2\) \\
	Max-2SAT & \texttt{t7pm3} & Unsatisfied clauses & 216 & 213 & \(-3\) \\
	\addlinespace
	\multicolumn{6}{@{}l}{\textit{500-vertex regular MaxCut}}\\
	MaxCut & \(d=3\) & Mean \(P(z)\) & 0.7140 & 0.7213 & \(+0.0073\) \\
	MaxCut & \(d=5\) & Mean \(P(z)\) & 0.7260 & 0.7287 & \(+0.0027\) \\
	MaxCut & \(d=10\) & Mean \(P(z)\) & 0.7100 & 0.7064 & \(-0.0036\) \\
	MaxCut & \(d=15\) & Mean \(P(z)\) & 0.6970 & 0.6917 & \(-0.0053\) \\
	MaxCut & \(d=20\) & Mean \(P(z)\) & 0.6850 & 0.6822 & \(-0.0028\) \\
	\addlinespace
	\multicolumn{6}{@{}l}{\textit{GSET MaxCut}}\\
	MaxCut & G14 & Cut size & 2,943 & 2,994 & \(+51\) \\
	MaxCut & G15 & Cut size & 2,928 & 2,958 & \(+30\) \\
	MaxCut & G22 & Cut size & 13,028 & 13,029 & \(+1\) \\
	MaxCut & G49 & Cut size & 6,000 & 6,000 & 0 \\
	MaxCut & G50 & Cut size & 5,880 & 5,874 & \(-6\) \\
	MaxCut & G55 & Cut size & 10,116 & 10,155 & \(+39\) \\
	\addlinespace
	\multicolumn{6}{@{}l}{\textit{Hard 3-COL: mean and between-model standard deviation for five models}}\\
	3-COL & \(n=50\) & Success rate & \(98.4\pm0.3\%\) & \(97.20\pm0.70\%\) &
	\(-1.20\) pp \\
	3-COL & \(n=100\) & Success rate & \(62.5\pm2.7\%\) & \(48.52\pm9.50\%\) &
	\(-13.98\) pp \\
	3-COL & \(n=150\) & Success rate & \(15.5\pm2.3\%\) & \(9.58\pm6.38\%\) &
	\(-5.92\) pp \\
	3-COL & \(n=200\) & Success rate & \(2.6\pm0.4\%\) & \(1.42\pm1.56\%\) &
	\(-1.18\) pp \\
	3-COL & \(n=300\) & Success rate & \(0.1\pm0.0\%\) & \(0.10\pm0.11\%\) &
	\(0.00\) pp \\
	3-COL & \(n=400\) & Success rate & \(0.0\pm0.0\%\) & \(0.02\pm0.04\%\) &
	\(+0.02\) pp \\
	\addlinespace
	\multicolumn{6}{@{}l}{\textit{Random MaxIS: aggregate across all density groups}}\\
	MaxIS & \(n=100\) & Legal set size & No specific data &
	\(38.6610\pm9.1445\) & -- \\
	MaxIS & \(n=400\) & Legal set size & No specific data &
	\(152.5755\pm34.7671\) & -- \\
	MaxIS & \(n=800\) & Legal set size & No specific data &
	\(301.5473\pm68.6825\) & -- \\
	MaxIS & \(n=1{,}600\) & Legal set size & No specific data &
	\(596.8575\pm136.8060\) & -- \\
\end{longtable}
\normalsize

As shown in Table~\ref{tab:reproduction-protocol}, the PyTorch
reconstruction uses the same inference settings as the original
\RUNCSP\ experiments. 
\emph{Attempts} is the number of independent runs with different random initial states. \emph{Iterations} is the number of recurrent message-passing steps in each run. \emph{Models} is the number of independently trained networks used for evaluation. This last setting is mainly relevant to hard 3-COL, for which the reported result is calculated across five trained models. 
The results for Spinglass Max-2SAT, regular MaxCut, GSET MaxCut, and hard 3-COL are close to those reported in the original paper. They recover the same numerical ranges and general performance trends \cite[Sec.~4]{toenshoff2021graph}.

\begin{table}[htbp]
	\centering
	\small
	\caption{Inference protocol alignment between the original \RUNCSP\
		paper and the PyTorch reconstruction baseline.}
	\label{tab:reproduction-protocol}
	
	\setlength{\tabcolsep}{5pt}
	
	\begin{tabular}{
			@{}
			>{\centering\arraybackslash}m{0.24\textwidth}
			>{\centering\arraybackslash}m{0.09\textwidth}
			>{\centering\arraybackslash}m{0.09\textwidth}
			>{\centering\arraybackslash}m{0.10\textwidth}
			>{\centering\arraybackslash}m{0.10\textwidth}
			>{\centering\arraybackslash}m{0.08\textwidth}
			>{\centering\arraybackslash}m{0.08\textwidth}
			@{}
		}
		\toprule
		& \multicolumn{2}{c}{Attempts}
		& \multicolumn{2}{c}{Iterations}
		& \multicolumn{2}{c}{Models} \\
		\cmidrule(lr){2-3}
		\cmidrule(lr){4-5}
		\cmidrule(lr){6-7}
		Task
		& Paper & Baseline
		& Paper & Baseline
		& Paper & Baseline \\
		\midrule
		Random Max-2SAT
		& 64 & 64
		& 100 & 100
		& 1 & 1 \\
		Spinglass Max-2SAT
		& 64 & 64
		& 100 & 100
		& 1 & 1 \\
		Regular MaxCut
		& 64 & 64
		& 100 & 100
		& 1 & 1 \\
		GSET MaxCut
		& 64 & 64
		& 500 & 500
		& 1 & 1 \\
		Hard 3-COL
		& 64 & 64
		& 100 & 100
		& 5 & 5 \\
		Random MaxIS
		& 64 & 64
		& 100 & 100
		& 1 & 1 \\
		\bottomrule
	\end{tabular}
\end{table}

For random MaxIS, the original paper presents the results only as
comparison curves in Figure~4 and does not provide the underlying
numerical values. An exact point-by-point error therefore cannot be
calculated. However, the inference budget and conflict-repair rule are
the same, and all final PyTorch outputs are valid independent sets.
Since the other experiments with reported numerical values are closely
reproduced, the random MaxIS results can also reasonably be treated as
closely aligned with the original results
\cite[Sec.~4.4 and Fig.~4]{toenshoff2021graph}.

One small metadata difference remains in the GSET data. The original
paper reports 12,468 edges for G55, while the local file header reports
12,498. The evaluation file was obtained directly from the original
\RUNCSP\ GitHub repository. This difference is recorded for
transparency, but it is not a main part of the reproduction analysis.

Overall, the PyTorch reconstruction is consistent with the original
\RUNCSP\ results and is suitable for use as the experimental baseline
in this study. It also provides a more accessible implementation for
current software environments. This makes the original method easier
for later researchers to run, inspect, reproduce, and extend.

\subsection{Experimental configuration}
\label{subsec:configuration}
The experiments compare the reproduced \RUNCSP{} baseline with the complete
proposed model described in Section~\ref{sec:twoset-runcsp}. This section first
presents the training configurations, including the number of recurrent
iterations and the model-specific settings for local and global pair edges. Then it illustrates the inference configurations, including the evaluation iterations,
attempts, and models used for each task.

\subsubsection{Training configuration}
Both implementations use Adam with an initial learning rate of \(0.001\),
weight decay of \(10^{-5}\), gradient clipping at norm \(1.0\), and an
iteration discount of \(0.95\). Both MaxIS models use the set-size weight
\(\kappa=1.0\). The proposed model uses a micro-batch size of 3, with
gradient accumulation of 11 steps for MaxIS and 14 steps for Max-2SAT and
MaxCut. It also uses a pair-CSP loss weight of \(0.2\), a
marginal-consistency weight of \(0.5\), and at most 4,096 sampled pairs per
iteration when computing the consistency term.

The proposed model also requires a pair-neighbourhood sampling budget that
is not used by the baseline. As described in
Section~\ref{sec:twoset-graph}, all local pair connections are
retained, while only a limited number of outgoing global connections are
sampled for each source pair. This limit is denoted by \(K\). Increasing
\(K\) allows each pair to communicate with a wider part of the pair graph,
but it also increases the number of pair-to-pair messages, GPU memory use,
and running time. The values in Table~\ref{tab:pair-global-budget} were
therefore selected as practical task-specific resource settings rather than
as theoretically optimal values. MaxIS and Max-2SAT use a wider sampled
global neighbourhood with \(K=16\). MaxCut uses \(K=4\) to reduce the
considerably larger cost of its pair-message computation. The same
neighbourhood settings are used when constructing the pair graph during the
reported training and inference runs.

\begin{table}[H]
	\centering
	\small
	\caption{Task-specific global pair-neighbourhood sampling budgets.}
	\label{tab:pair-global-budget}
	\begin{tabular}{@{}cc@{}}
		\toprule
		Task & Maximum global edges \(K\) \\
		\midrule
		Max-2SAT & 16 \\
		MaxCut & 4 \\
		MaxIS & 16 \\
		\bottomrule
	\end{tabular}
\end{table}

For all three tasks, the pair graph is enabled, all local connections are
retained, and global sampling uses seed \(0\). The effective pair
neighbourhood in the reported training and inference runs therefore consists
of all local connections together with global connections sampled using the
task-specific values of \(K\) in
Table~\ref{tab:pair-global-budget}.

Table~\ref{tab:training-configuration} reports the main task-specific
training configurations. These include the variable and pair-state dimensions,
the number of recurrent message-passing iterations used during training, the
effective batch size after gradient accumulation, and the epoch of the selected
checkpoint.
\begin{table}[H]
	\centering
	\scriptsize
	\caption{Task-specific training configurations. The effective batch size
		includes gradient accumulation.}
	\label{tab:training-configuration}
	\setlength{\tabcolsep}{3pt}
	
	\begin{tabular}{
			@{}
			>{\centering\arraybackslash}m{0.12\textwidth}
			>{\centering\arraybackslash}m{0.2\textwidth}
			>{\centering\arraybackslash}m{0.08\textwidth}
			>{\centering\arraybackslash}m{0.08\textwidth}
			>{\centering\arraybackslash}m{0.08\textwidth}
			>{\centering\arraybackslash}m{0.08\textwidth}
			>{\centering\arraybackslash}m{0.08\textwidth}
			@{}
		}
		\toprule
		Task
		& Method
		& \shortstack[c]{Variable\\dim.}
		& \shortstack[c]{Pair\\dim.}
		& \shortstack[c]{Train\\iterations}
		& \shortstack[c]{Effective\\batch}
		& \shortstack[c]{Best\\epoch} \\
		\midrule
		Max-2SAT & \RUNCSP & 128 & --  & 30 & 64 & 21 \\
		& \Proposed & 128 & 128 & 30 & 42 & 16 \\
		\addlinespace
		MaxCut & \RUNCSP & 128 & -- & 30 & 10 & 17 \\
		& \Proposed & 128 & 64 & 30 & 42 & 1 \\
		\addlinespace
		MaxIS & \RUNCSP & 128 & --  & 30 & 10 & 11 \\
		& \Proposed & 128 & 128 & 30 & 33 & 27 \\
		\bottomrule
	\end{tabular}
\end{table}

The baseline models are trained for 25 epochs. Early stopping ends the proposed
MaxIS, Max-2SAT, and MaxCut runs after epochs 33, 22, and 20, respectively,
while the selected checkpoints come from epochs 27, 16, and 1. Although all
models use 30 recurrent iterations during training, the two architectures do
not have comparable training costs. The proposed model is substantially larger
and contains additional recurrent states, message functions, loss terms, and
parameters.

One might therefore expect the proposed model to require longer optimisation,
but this pattern is not observed consistently. The selected Max-2SAT checkpoint
appears earlier than that of the baseline, while the best MaxCut checkpoint is
found after the first epoch. It remains possible that additional training
epochs, or a different training schedule, could produce a better TwoSet
checkpoint. Nevertheless, the current runs provide sufficient trained models
for the comparative analysis conducted in this study. The practical quality of
the early MaxCut checkpoint is assessed through the evaluation results rather
than inferred from its epoch number alone.

\subsubsection{Inference Configuration}
\label{subsubsec:inference-configuration}

An \emph{attempt} is one independent run of the recurrent solver with a new
random initialization of its recurrent states. Within each attempt, the model
runs for a fixed number of \emph{iterations}. Since every iteration produces one
complete hard assignment, the number of evaluated candidates is the attempts multiplied by the iterations per attempt. These
candidates are complete assignments to all variables, rather than variable
nodes or pair nodes. Different iterations may produce the same assignment,
so this number represents a search budget rather than a guaranteed number of
distinct solutions. The inference settings used in the main model comparison are reported in Table~\ref{tab:inference-configuration}.

\begin{table}[H]
	\centering
	\scriptsize
	\caption{Inference configurations used in the main model comparison.}
	\label{tab:inference-configuration}
	\setlength{\tabcolsep}{3pt}
	\begin{tabular}{
			@{}
			>{\centering\arraybackslash}m{0.13\textwidth}
			>{\centering\arraybackslash}m{0.10\textwidth}
			>{\centering\arraybackslash}m{0.10\textwidth}
			>{\centering\arraybackslash}m{0.10\textwidth}
			>{\centering\arraybackslash}m{0.16\textwidth}
			>{\centering\arraybackslash}m{0.16\textwidth}
			>{\centering\arraybackslash}m{0.16\textwidth}
			@{}
		}
		\toprule
		Task &
		\shortstack[c]{\RUNCSP\\iterations} &
		\shortstack[c]{\RUNCSP\\attempts} &
		\shortstack[c]{\RUNCSP\\candidates} &
		\shortstack[c]{\Proposed\\iterations} &
		\shortstack[c]{\Proposed\\attempts} &
		\shortstack[c]{\Proposed\\candidates} \\
		\midrule
		Max-2SAT & 100 & 64 & 6,400 & 50 & 4 & 200 \\
		\addlinespace
		MaxCut & 100 & 64 & 6,400 & 100 & 2 & 200 \\
		\addlinespace
		MaxIS & 100 & 64 & 6,400 & 50 & 2 & 100 \\
		\bottomrule
	\end{tabular}
\end{table}

As shown in Table~\ref{tab:inference-configuration}, \RUNCSP\ uses
64 attempts with 100 iterations per attempt for all three tasks, giving
6,400 candidate assignments per instance. For Max-2SAT, the proposed model
uses four attempts with 50 iterations, giving 200 candidates. For MaxCut,
it uses two attempts with 100 iterations, also giving 200 candidates. The
reported MaxCut comparison uses only the five sets of 500-vertex regular
graphs. The GSET is not used for the evaluation of the proposed model. For
MaxIS, the proposed model uses two attempts with 50 iterations, giving 100
candidates. Both methods finally output legal independent sets for MaxIS.

The proposed model uses fewer attempts and iterations because its
computational cost is much higher. In addition to the original variable
states, every iteration updates \(\binom{n}{2}\) pair states and processes
the associated variable--pair and pair--pair messages. The available
hardware could therefore not support the same inference budget as
\RUNCSP, especially on larger evaluation instances. This smaller search
budget may affect the performance of the proposed model. More iterations
allow the recurrent states more time to refine the assignment, while more
attempts provide additional random initializations and increase the chance
of finding a better solution. The original \RUNCSP\ also improves its search
by performing multiple randomly initialized runs and selecting the best
result \cite[Sec.~3.1]{toenshoff2021graph}. The reported results should
therefore be interpreted as the performance of the proposed model under a
more limited inference budget.

\subsection{Experimental results}
\label{subsec:results}
This subsection presents the direct experimental results and compares the
proposed model with the \RUNCSP\ baseline. The results are discussed in the
same order as the evaluation datasets introduced above.
\subsubsection{Max-2SAT and Regular MaxCut}
\label{subsubsec:max2sat-maxcut-results}

The proposed model was also evaluated on Max-2SAT and Regular MaxCut. The
Max-2SAT results are presented first, followed by the Regular-MaxCut results.
Relative to the reproduced \RUNCSP\ baseline, Max-2SAT shows only a small
performance decrease, whereas Regular MaxCut shows a clearer decrease.

For Max-2SAT, performance is measured using both the mean number of
unsatisfied clauses and the satisfied-clause ratio. A lower number of
unsatisfied clauses and a higher satisfied-clause ratio indicate a better
solution. Table~\ref{tab:max2sat-results} reports the results on the random
800-variable evaluation set and the five structured spin-glass formulas.

\begin{table}[H]
	\centering
	\small
	\caption{Max-2SAT results. A lower mean number of unsatisfied clauses and
		a higher satisfied-clause ratio are better.}
	\label{tab:max2sat-results}
	\setlength{\tabcolsep}{3pt}
	\begin{tabular}{
			@{}
			>{\centering\arraybackslash}m{0.2\textwidth}
			>{\centering\arraybackslash}m{0.17\textwidth}
			>{\centering\arraybackslash}m{0.17\textwidth}
			>{\centering\arraybackslash}m{0.2\textwidth}
			>{\centering\arraybackslash}m{0.2\textwidth}
			@{}
		}
		\toprule
		Dataset &
		\shortstack[c]{\RUNCSP\\mean unsatisfied} &
		\shortstack[c]{\RUNCSP\\satisfied ratio} &
		\shortstack[c]{\Proposed\\mean unsatisfied} &
		\shortstack[c]{\Proposed\\satisfied ratio} \\
		\midrule
		\texttt{2SAT\_800\_Eval}
		& \textbf{198.7541}
		& \textbf{0.942948}
		& 203.6990
		& 0.940791 \\
		
		Spin-glass set
		& \textbf{96.8}
		& \textbf{0.896425}
		& 100.8
		& 0.893291 \\
		\bottomrule
	\end{tabular}
\end{table}

On the random 800-variable set, the proposed model satisfies \(94.0791\%\)
of the clauses, compared with \(94.2948\%\) for \RUNCSP. This is a decrease
of \(0.216\) percentage points. The five spin-glass formulas show a similarly
small decrease, from \(89.6425\%\) to \(89.3291\%\). The proposed model
therefore performs slightly worse on both Max-2SAT datasets, although the
differences are modest.

The Regular-MaxCut results show a clearer decrease. Performance is evaluated
using the mean cut size and the normalised \(P(z)\) measure. Higher values are
better for both metrics. Table~\ref{tab:maxcut-results} compares the two
models on 1,000 regular graphs for each vertex degree.

\begin{table}[H]
	\centering
	\scriptsize
	\caption{Regular-MaxCut results on 1,000 graphs per degree. Larger cut size
		and larger \(P(z)\) are better.}
	\label{tab:maxcut-results}
	\begin{tabular}{
			@{}
			>{\centering\arraybackslash}m{0.10\textwidth}
			>{\centering\arraybackslash}m{0.12\textwidth}
			>{\centering\arraybackslash}m{0.17\textwidth}
			>{\centering\arraybackslash}m{0.12\textwidth}
			>{\centering\arraybackslash}m{0.17\textwidth}
			>{\centering\arraybackslash}m{0.10\textwidth}
			@{}
		}
		\toprule
		Degree \(d\) &
		\shortstack[c]{\RUNCSP\\mean cut} &
		\shortstack[c]{\Proposed\\mean cut} &
		\shortstack[c]{\RUNCSP\\\(P(z)\)} &
		\shortstack[c]{\Proposed\\\(P(z)\)} &
		\(\Delta P\) \\
		\midrule
		3  & \textbf{687.317}  & 552.189  & \textbf{0.7213} & 0.4092 & \(-0.3121\) \\
		5  & \textbf{1032.481} & 865.803  & \textbf{0.7287} & 0.4308 & \(-0.2979\) \\
		10 & \textbf{1808.410} & 1622.756 & \textbf{0.7064} & 0.4715 & \(-0.2349\) \\
		15 & \textbf{2545.044} & 2316.223 & \textbf{0.6917} & 0.4557 & \(-0.2360\) \\
		20 & \textbf{3262.858} & 2976.896 & \textbf{0.6822} & 0.4265 & \(-0.2557\) \\
		\bottomrule
	\end{tabular}
\end{table}

\begin{figure}[htbp]
	\centering
	\includegraphics[width=0.78\textwidth]{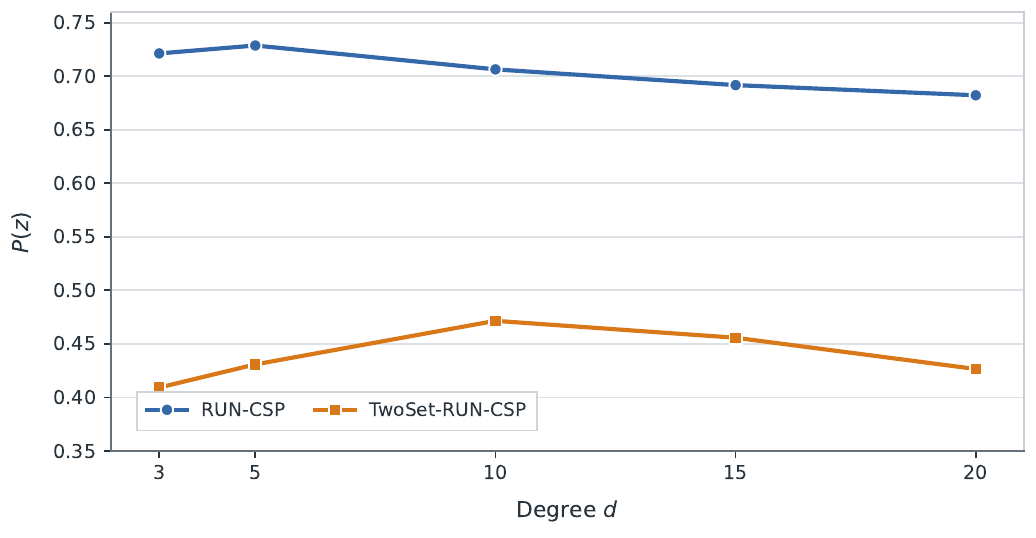}
	\caption{Normalised \(P(z)\) scores on 1,000 regular graphs for each
		vertex degree. Higher values are better.}
	\label{fig:maxcut-pz}
\end{figure}

Figure~\ref{fig:maxcut-pz} visualises how the normalised \(P(z)\) score changes
with vertex degree. \RUNCSP{} performs better at every degree. Its score increases
slightly from \(d=3\) to \(d=5\), before decreasing gradually at higher
degrees. In contrast, the proposed model's score increases from \(0.4092\) at \(d=3\)
to its highest value of \(0.4715\) at \(d=10\), before decreasing to \(0.4265\)
at \(d=20\).

Consequently, the \(P(z)\) deficit narrows from \(0.3121\) at \(d=3\) to
\(0.2349\) at \(d=10\), remains almost unchanged at \(d=15\), and widens again
to \(0.2557\) at \(d=20\). The proposed model therefore performs relatively
better at moderate degrees, but there is no consistent improvement as the
degree continues to increase.

The proposed model produces a smaller cut on every paired regular-graph
instance at every degree. Its mean raw-cut deficit decreases from \(19.66\%\)
at degree \(3\) to \(8.76\%\) at degree \(20\). Taken together, the decreases in cut size and \(P(z)\) are clearly larger than those observed on Max-2SAT.

Overall, the proposed model shows a small performance decrease on Max-2SAT
and a clearer decrease on Regular MaxCut. These results contrast with its improvement on larger
MaxIS graphs and show that the benefit of adding pair states depends on the
CSP task rather than applying generally to all binary graph problems.

\subsubsection{Maximum independent set}
\label{subsubsec:maxis-results}

Both models use the same MaxIS scoring procedure. Each candidate assignment
is repaired into a legal independent set before its size is counted. The
reported scores therefore use the same feasibility criterion, although the
two models use different inference budgets, as discussed at the end of this
section.

Table~\ref{tab:maxis-main-results} presents the main results on 5,100 graphs
at each size. The mean difference is calculated as the proposed result minus
the reproduced \RUNCSP\ result, and the relative difference is measured
against the reproduced baseline.

\begin{table}[H]
	\centering
	\small
	\caption{MaxIS results on 5,100 graphs at each scale. Relative difference
		is calculated against the reproduced \RUNCSP\ baseline. The
		\Proposed\ ratio is the mean independent-set size divided by \(n\).}
	\label{tab:maxis-main-results}
	\begin{tabular}{
			@{}
			>{\centering\arraybackslash}m{0.06\textwidth}
			>{\centering\arraybackslash}m{0.11\textwidth}
			>{\centering\arraybackslash}m{0.19\textwidth}
			>{\centering\arraybackslash}m{0.11\textwidth}
			>{\centering\arraybackslash}m{0.11\textwidth}
			>{\centering\arraybackslash}m{0.2\textwidth}
			@{}
		}
		\toprule
		\(n\) &
		\shortstack[c]{\RUNCSP\\mean size} &
		\shortstack[c]{\Proposed\\mean size} &
		\shortstack[c]{Mean\\difference} &
		\shortstack[c]{Relative\\difference} &
		\shortstack[c]{\Proposed\\ratio} \\
		\midrule
		100  & \textbf{38.6610} & 38.5229
		& \(-0.1380\) & \(-0.36\%\) & 0.3852 \\
		
		400  & 152.5755 & \textbf{155.9957}
		& \(+3.4202\) & \(+2.24\%\) & 0.3900 \\
		
		800  & 301.5473 & \textbf{312.4457}
		& \(+10.8984\) & \(+3.61\%\) & 0.3906 \\
		
		1600 & 596.8575 & \textbf{625.5884}
		& \(+28.7310\) & \(+4.81\%\) & 0.3910 \\
		\bottomrule
	\end{tabular}
\end{table}

At the training size of \(n=100\), the two models perform almost identically:
the proposed model selects only \(0.1380\) fewer vertices on average. From
\(n=400\) onwards, however, TwoSet--RUN-CSP performs better. Its relative
improvement increases from \(2.24\%\) at \(n=400\) to \(4.81\%\) at
\(n=1600\). This suggests that its advantage becomes more pronounced as the
test graphs grow beyond the training size.

Table~\ref{tab:maxis-model-sd} reports the mean final legal
independent-set size and sample SD across the 5,100 test graphs at each scale.
\begin{table}[H]
	\centering
	\small
	\caption{Mean final legal independent-set size \(\pm\) sample SD on the
		5,100 MaxIS test graphs at each scale. }
	\label{tab:maxis-model-sd}
	\begin{tabular}{@{}ccc@{}}
		\toprule
		\(n\) &
		\shortstack[c]{\RUNCSP\\mean size \(\pm\) SD} &
		\shortstack[c]{Proposed\\mean size \(\pm\) SD} \\
		\midrule
		
		100
		& \(38.6610 \pm \mathbf{9.1454}\)
		& \(38.5229 \pm 9.3020\) \\
		
		400
		& \(152.5755 \pm \mathbf{34.7705}\)
		& \(155.9957 \pm 36.4706\) \\
		
		800
		& \(301.5473 \pm \mathbf{68.6892}\)
		& \(312.4457 \pm 72.4534\) \\
		
		1600
		& \(596.8575 \pm \mathbf{136.8194}\)
		& \(625.5884 \pm 145.1385\) \\
		
		\bottomrule
	\end{tabular}
\end{table}

\begin{figure}[htbp]
	\centering
	\includegraphics[width=1\textwidth]
	{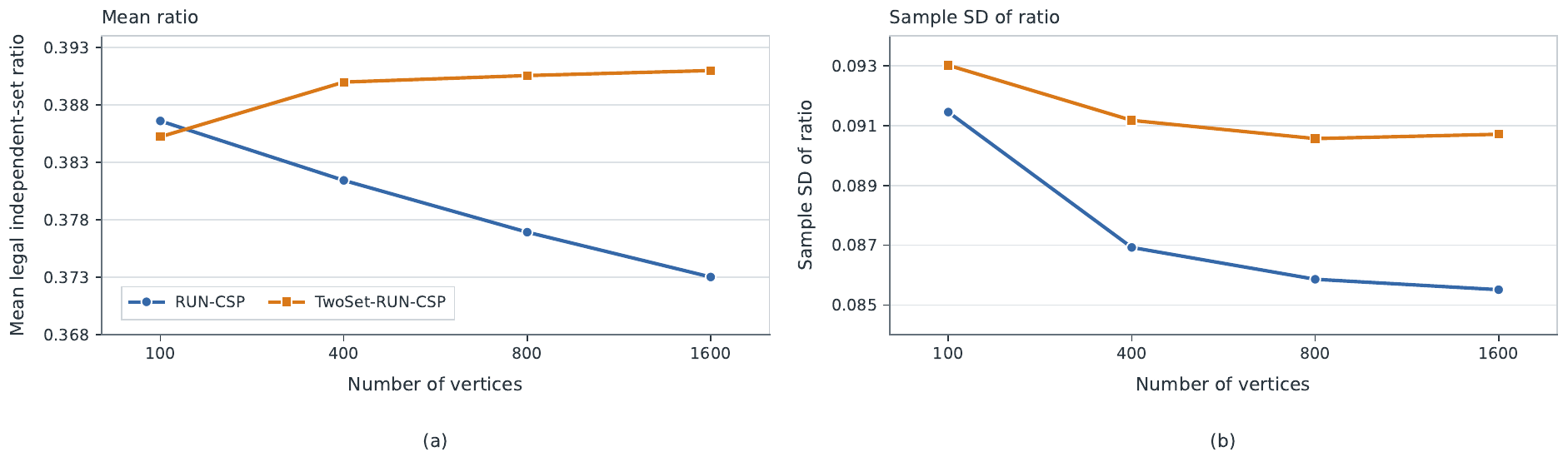}
	\caption{MaxIS results across graph sizes. Panel (a) shows the mean valid
		independent-set ratio \(\lvert I\rvert/n\). Panel (b) shows the sample
		SD of this ratio across the 5,100 fixed test instances at each size.
		Each evaluation set contains 51 average-degree groups, and both models
		were trained on 100-vertex graphs.}
	\label{fig:maxis-size-ratio}
\end{figure}

Because raw independent-set sizes increase with \(n\), size generalisation is
compared using the valid independent-set ratio

\[
r_g = \frac{\lvert I_g\rvert}{n},
\]

where \(I_g\) is the legal independent set returned for graph \(g\).
Figure~\ref{fig:maxis-size-ratio} reports the mean and sample SD of this ratio
in separate panels.

Panel (a) shows that TwoSet--RUN-CSP maintains a mean ratio close to \(0.39\)
as graph size increases, whereas the \RUNCSP\ ratio decreases from \(0.3866\)
at \(n=100\) to \(0.3730\) at \(n=1600\). This supports better size
generalisation by the proposed model. Panel (b) shows that the \RUNCSP\ SD
decreases from \(0.0915\) to \(0.0855\), while the proposed model remains close
to \(0.09\) and has a slightly larger normalised SD at every scale. The
larger-scale gains should therefore not be interpreted as lower overall
dispersion across the test graphs.

Because both models were evaluated on the same 5,100 graphs at each size, a
paired analysis was conducted using

\[
d_g
=
\left\lvert I_g^{\text{TwoSet}}\right\rvert
-
\left\lvert I_g^{\text{RUN-CSP}}\right\rvert .
\]

Positive values favour TwoSet--RUN-CSP, while negative values favour
\RUNCSP. Table~\ref{tab:maxis-paired-results} reports the distribution of
these differences, the win/tie/loss counts, and the number of average-degree
groups in which the proposed model achieves the higher mean result.

\begin{table}[H]
	\centering
	\scriptsize
	\caption{Paired MaxIS comparison on the same 5,100 graphs at each size.
		Paired differences are measured in numbers of selected vertices. The
		second column reports the mean \(\pm\) sample SD of the paired
		differences, while the 95\% confidence interval quantifies uncertainty
		in their mean. These statistics describe the fixed test instances and
		archived checkpoints, not variation across independent training runs.}
	\label{tab:maxis-paired-results}
	\begin{tabular}{
			@{}
			>{\centering\arraybackslash}m{0.05\textwidth}
			>{\centering\arraybackslash}m{0.18\textwidth}
			>{\centering\arraybackslash}m{0.16\textwidth}
			>{\centering\arraybackslash}m{0.15\textwidth}
			>{\centering\arraybackslash}m{0.17\textwidth}
			>{\centering\arraybackslash}m{0.14\textwidth}
			@{}
		}
		\toprule
		\(n\) &
		\shortstack[c]{Paired difference\\mean \(\pm\) SD} &
		95\% paired CI &
		\shortstack[c]{Median\\\([Q_1,Q_3]\)} &
		\shortstack[c]{\Proposed\\win/tie/loss} &
		\shortstack[c]{Average-degree\\groups won} \\
		\midrule
		100  & \(-0.1380 \pm 0.8034\) &
		\([-0.1601,-0.1160]\) &
		\(0\;[-1,0]\) &
		\(864/2868/1368\) &
		\(10/51\) \\
		
		400  & \(+3.4202 \pm 2.6452\) &
		\([3.3476,3.4928]\) &
		\(3\;[2,5]\) &
		\(4422/379/299\) &
		\(51/51\) \\
		
		800  & \(+10.8984 \pm 4.9155\) &
		\([10.7635,11.0333]\) &
		\(10\;[7,14]\) &
		\(5070/14/16\) &
		\(51/51\) \\
		
		1600 & \(+28.7310 \pm 9.5626\) &
		\([28.4685,28.9934]\) &
		\(27\;[21,36]\) &
		\(5100/0/0\) &
		\(51/51\) \\
		\bottomrule
	\end{tabular}
\end{table}

The paired-difference SD is much smaller than either model-level SD, showing
that much of the cross-instance variation is shared by the two models. The
paired results show no advantage at the training size of \(n=100\). From
\(n=400\) onwards, however, the proposed model wins on most matched instances
and in all 51 average-degree groups. At \(n=1600\), it returns a larger
independent set on all 5,100 graphs. The positive medians and interquartile
ranges confirm that the larger-scale gains are broadly shared rather than
driven by a small number of unusually favourable instances.

These statistics use one final repaired solution per graph from one archived
checkpoint for each model, so they do not measure variation across repeated
training or inference runs. Finally, the proposed model evaluates only 100
candidate assignments per graph, compared with 6,400 for \RUNCSP. Its
improvement therefore cannot be attributed to testing more candidates,
although this is not a direct comparison of total computational cost because
each TwoSet--RUN-CSP iteration is more expensive.

\subsection{Local-only ablation study}
\label{subsec:local-only-ablation}

To examine the influence of sampled global pair connections relative to the
retained local connections, the global-edge budget was set to \(K=0\),
producing a local-only variant. All other training, inference, and evaluation
settings were kept consistent with the previous experiments.

We first consider Max-2SAT. Table~\ref{tab:local-only-max2sat} compares the
satisfied-clause ratios of the complete and local-only models on the random
800-variable and spin-glass evaluation sets.

\begin{table}[H]
	\centering
	\small
	\caption{Local-only ablation results for Max-2SAT. Higher
		satisfied-clause ratios are better. Difference is calculated as
		local-only minus the complete model in percentage points (pp).}
	\label{tab:local-only-max2sat}
	\begin{tabular}{@{}lccc@{}}
		\toprule
		Dataset &
		\shortstack[c]{Complete model\\satisfied ratio} &
		\shortstack[c]{Local-only\\satisfied ratio} &
		Difference \\
		\midrule
		\texttt{2SAT\_800\_Eval}
		& 0.940791
		& \textbf{0.941873}
		& \(+0.1082\) pp \\
		
		Spin-glass set
		& \textbf{0.893291}
		& 0.890251
		& \(-0.3040\) pp \\
		\bottomrule
	\end{tabular}
\end{table}

On the 5,100 random 800-variable formulas, local-only performs slightly
better than the complete model, increasing the satisfied-clause ratio by
\(0.1082\) percentage points. The direction is reversed on the spin-glass
set, where the complete model performs better by approximately \(0.3040\)
percentage points, although this set contains only five formulas. The
differences are relatively small and change direction between the two
datasets. The Max-2SAT results therefore do not show a consistent benefit
from the sampled global pair connections.

A much larger performance decrease is observed on Regular MaxCut when the
sampled global connections are removed. Table~\ref{tab:local-only-maxcut} compares the mean cut size and normalised
\(P(z)\) score of the two variants across the five graph degrees.

\begin{table}[H]
	\centering
	\scriptsize
	\caption{Local-only ablation results for Regular MaxCut on 1,000 graphs
		per degree. Larger mean cut sizes and larger \(P(z)\) values are
		better.}
	\label{tab:local-only-maxcut}
	\begin{tabular}{@{}ccccc@{}}
		\toprule
		Degree \(d\) &
		\shortstack[c]{Complete model\\mean cut} &
		\shortstack[c]{Local-only\\mean cut} &
		\shortstack[c]{Complete model\\\(P(z)\)} &
		\shortstack[c]{Local-only\\\(P(z)\)} \\
		\midrule
		3
		& \textbf{552.189}
		& 380.177
		& \textbf{0.409200}
		& 0.011956 \\
		
		5
		& \textbf{865.803}
		& 631.802
		& \textbf{0.430762}
		& 0.012168 \\
		
		10
		& \textbf{1622.756}
		& 1263.196
		& \textbf{0.471503}
		& 0.016692 \\
		
		15
		& \textbf{2316.223}
		& 1891.765
		& \textbf{0.455693}
		& 0.017315 \\
		
		20
		& \textbf{2976.896}
		& 2522.230
		& \textbf{0.426549}
		& 0.019883 \\
		\bottomrule
	\end{tabular}
\end{table}

The complete model performs substantially better at every degree, and
local-only produces a smaller cut on all 5,000 regular-graph instances. The
mean cut rate of local-only ranges from approximately \(50.44\%\) to
\(50.69\%\), which is close to a random division of the vertices. Compared
with the relatively small changes observed on Max-2SAT, removing the sampled
global connections causes a much larger performance decrease on MaxCut.
Under the matched experimental settings, this result indicates that the
global pair pathway makes a substantial contribution to the MaxCut
performance achieved by the complete model.

However, the selected local-only checkpoint occurs at epoch \(0\), with no
improvement recorded in later epochs. The current experiment therefore
cannot determine whether the difference is caused by the additional
structural information provided by global connections, their effect on model
optimisation, or both.

The MaxIS results provide a further contrast. Table~\ref{tab:local-only-maxis}
compares the mean final legal independent-set sizes of the complete and
local-only models. The difference is calculated as the local-only result
minus the complete-model result.

\begin{table}[H]
	\centering
	\small
	\caption{Local-only ablation results for MaxIS on 5,100 graphs at each
		scale. Larger mean independent-set sizes are better. Difference is
		calculated as local-only minus the complete model.}
	\label{tab:local-only-maxis}
	\begin{tabular}{@{}cccc@{}}
		\toprule
		\(n\) &
		\shortstack[c]{Complete model\\mean size} &
		\shortstack[c]{Local-only\\mean size} &
		Difference \\
		\midrule
		100
		& \textbf{38.5229}
		& 38.4337
		& \(-0.0892\) \\
		
		400
		& 155.9957
		& \textbf{156.0200}
		& \(+0.0243\) \\
		
		800
		& 312.4457
		& \textbf{312.4757}
		& \(+0.0300\) \\
		
		\(1{,}600\)
		& \textbf{625.5884}
		& 625.3737
		& \(-0.2147\) \\
		\bottomrule
	\end{tabular}
\end{table}

Unlike MaxCut, the two MaxIS variants produce very similar results at all
four graph sizes, with a maximum relative mean difference of approximately
\(0.23\%\). Local-only is slightly better at \(n=400\) and \(n=800\),
whereas the complete model is slightly better at \(n=100\) and \(n=1600\).
Compared with the reproduced \RUNCSP{} baseline reported previously,
local-only still improves the mean result by approximately \(2.26\%\),
\(3.62\%\), and \(4.78\%\) at \(n=400\), \(800\), and \(1600\),
respectively. The larger-scale MaxIS improvement therefore does not appear
to depend strongly on the sampled global pair connections.

Overall, removing sampled global pair connections has little effect on
MaxIS and produces only small, mixed changes on Max-2SAT, but causes a much
larger performance decrease on Regular MaxCut. This contrast suggests that
global pair communication plays a more important role in MaxCut than in the
other two tasks under the tested settings. Since the complete MaxCut model
uses a relatively small global-edge budget of \(K=4\), testing larger values
of \(K\) may reveal whether additional global connections can further improve
TwoSet--RUN-CSP and narrow its performance gap to the reproduced \RUNCSP{}
baseline. However, the current ablation compares only \(K=0\) with \(K=4\)
and therefore does not establish that performance will increase
monotonically with the global-edge budget.

\section{Discussion}

The results show a clear task-dependent pattern. On MaxIS, the proposed model
performs slightly worse than \RUNCSP\ on the 100-vertex graphs, but performs
better on the 400-, 800-, and 1,600-vertex graphs. The improvement increases
with graph size and reaches \(4.81\%\) at 1,600 vertices. Although the proposed
model has a slightly larger sample SD at each scale, the paired and group-level
comparisons show that the gains on larger graphs are broadly shared rather
than caused by a small number of favourable instances. In contrast, the model shows a small performance decrease on Max-2SAT and a clearer decrease on Regular MaxCut. Its benefit is therefore task dependent.

The MaxIS results suggest that the pair representation is useful for this
task. MaxIS requires the model to select many vertices while preventing
adjacent vertices from being selected together. Pair states can directly
represent relationships between two selection variables, while messages
between overlapping pairs can combine related exclusion information. This
may become more useful as the graph grows, which is consistent with the
increasing improvement from 400 to 1,600 vertices. Moreover, the local-only
ablation produces only very small changes and retains the improvement over
\RUNCSP\ on the larger graphs. The MaxIS gain therefore appears to come mainly
from the pair-augmented architecture and local pair interactions, rather than
from sampled global pair communication.

The proposed model also evaluates only 100 candidate assignments on MaxIS,
compared with 6,400 for \RUNCSP. Its improvement therefore cannot be explained
by testing more candidate solutions. Achieving better results on larger
graphs despite this much smaller search budget provides further evidence that
the pair-based modification is useful for large-scale MaxIS.

The decreases on Max-2SAT are relatively small. \RUNCSP\ already uses
relation-specific message functions to distinguish different literal
patterns, so the pair pathway may provide only limited additional information
for this task \cite[Secs.~3.1, 4.1--4.2]{toenshoff2021graph}. The local-only
ablation also produces only small and mixed changes across the two datasets.
Sampled global pair connections therefore do not show a consistent effect on
Max-2SAT under the tested settings.

The weaker MaxCut results may have several causes. Each graph edge already
directly represents the inequality relation between its endpoints, allowing
the original variable-to-variable pathway in \RUNCSP\ to communicate the main
constraint effectively. In addition, only a limited set of training
configurations was tested. Because the proposed model is more expensive, it
was trained and evaluated with smaller optimisation and search budgets.
Longer training, additional tuning, or more inference attempts may therefore
improve its results.

The global-edge setting may also be important for MaxCut. Reducing the budget
from \(K=4\) to \(K=0\) causes a substantial performance decrease at every
degree, whereas removing global connections has little effect on MaxIS and
Max-2SAT. This suggests that global pair communication plays a more important
role in MaxCut. Since the complete MaxCut model uses only \(K=4\), compared
with \(K=16\) for the other tasks, a larger global-edge budget might improve
its performance and narrow the gap to the \RUNCSP\ baseline. However, the
current ablation compares only \(K=0\) and \(K=4\), and the local-only result
comes from a single training run whose selected checkpoint occurs at epoch
\(0\). Further experiments are therefore required to determine whether a
larger value of \(K\) would provide additional improvement.

The current implementation uses canonical endpoint ordering and role-specific transformations. Permutation equivariance under arbitrary variable relabelling is therefore not established.

Overall, the pair-augmented architecture improves large-scale MaxIS, has only
a small effect on Max-2SAT, and remains weaker than \RUNCSP\ on MaxCut. The
ablation further suggests that sampled global pair connections are not
important for the first two tasks but may be more valuable for MaxCut. The
current MaxCut result may therefore reflect both its limited training
configuration and its relatively small global-edge budget.

\section{Responsible Research Considerations}
\label{sec:ethical-considerations}

This project evaluates a neural heuristic for MAX-CSP using generated
instances and public benchmark datasets. These datasets contain abstract
graphs, Boolean formulae, and constraints. They do not contain personal
information, involve human participants, or make decisions about individuals.
Consequently, consent, privacy, discrimination, and direct harm to the public
did not arise in the experiments conducted in this study. The main relevant
considerations are therefore research integrity, reliability, computational
cost, reproducibility, and correct attribution.

The BCS and ACM codes identify honest reporting, professional competence, the
public interest, and the avoidance of harm as important professional
responsibilities \cite{bcsCodeConduct,acm2018Code}. UKRIO similarly identifies
transparency, repeatability, reproducibility, and trustworthiness as principles
of good research practice \cite{ukrio2025Code}. This project addresses these
responsibilities by reporting both positive and negative results.
TwoSet--RUN-CSP improves MaxIS performance under the tested settings, but it
does not improve Max-2SAT or MaxCut. The model is therefore not described as
generally superior to RUN-CSP. Such disclosure allows the results to be interpreted with the experimental
differences in view.

TwoSet--RUN-CSP is a stochastic approximation method and does not provide a
proof of optimality. Consistent with the validity, reliability, transparency,
and accountability principles identified by the NIST AI Risk Management
Framework \cite{tabassi2023airmf}, both models were evaluated using the same
stated task definitions and task-specific scoring rules. Once a candidate
assignment had been produced, its objective value was calculated
deterministically. The results were obtained from repeated inference attempts
and large test sets, with several instance sizes used where the available
datasets permitted. The reported results therefore support comparisons under
the tested datasets and configurations, but they are not presented as
guarantees of optimality or performance on every possible instance.

The PyTorch version was reconstructed from scratch with the original
TensorFlow implementation used as a reference, so the resulting code has only limited overlap with the original source. Both the RUN-CSP paper and repository are explicitly cited, so the origin of the reference implementation is
clearly acknowledged. The repository is also released under the GNU GPL~v3,
which permits its code to be used and modified, including through direct reuse \cite{toenshoffRUNCSPrepo}. Given the limited direct reuse, clear attribution,
and permission provided by the licence, no copyright, plagiarism, or
attribution conflict was identified within the scope of this study
\cite{copyrightAct1988}.

No material legal, ethical, or professional concerns were identified within the scope of this project. Any public distribution of the accompanying code should continue to comply with the applicable attribution and licensing requirements.

\section{Conclusion}
\label{sec:conclusion}

This study investigated whether recurrent pair representations can
improve the solution quality and size generalisation of RUN-CSP. A PyTorch
implementation of RUN-CSP was first reconstructed and validated, providing a
practical baseline for this study and future research. TwoSet--RUN-CSP was
then developed by adding recurrent states for pairs of variables, together
with local and sampled global communication between overlapping pairs.

The results show that the effect of the pair representation is strongly task
dependent. On MaxIS, the proposed model was slightly worse at the training
scale of \(n=100\), but outperformed \RUNCSP\ by \(2.24\%\), \(3.61\%\), and
\(4.81\%\) at \(n=400\), \(800\), and \(1600\), respectively. This improvement
was achieved despite evaluating only 100 candidate assignments, compared with
6,400 for \RUNCSP. In contrast, the proposed model was slightly worse on
Max-2SAT and substantially worse on Regular MaxCut.

The local-only ablation provides a clearer interpretation of these results.
Removing sampled global pair connections has little effect on MaxIS and
produces only small, mixed changes on Max-2SAT. The large-scale MaxIS
improvement therefore appears to come mainly from the pair representation and
local pair interactions. However, removing global connections causes a much
larger decrease on MaxCut, suggesting that global pair communication is more
important for this task. Since the complete MaxCut model uses only \(K=4\),
compared with \(K=16\) for the other tasks, its relatively small global-edge
budget may contribute to the remaining performance gap. The limited training
configurations tested may also affect the MaxCut result.

The research question therefore has a task-dependent answer. Recurrent pair
states can improve size generalisation when the representation matches the
structure of the task, as shown by large-scale MaxIS, but they do not produce
a generally better solver across all tested binary MAX-CSP tasks. The model
also requires substantially more computation because the number of pair
states grows quadratically with the number of variables. Under the current
settings, this additional cost produces a clear performance benefit only for
large MaxIS instances.

Future work could test more training configurations and inference budgets,
compare the models under matched computational resources, and evaluate several
larger values of \(K\) for MaxCut. This would help determine whether wider
global communication can improve its performance and narrow the gap to
\RUNCSP. Sparse or adaptive pair construction could also reduce the cost of
the model. Overall, this study shows that pair-level recurrent memory can be
valuable, but its effectiveness depends on the task structure, the pair
connections used, and the available computational budget.

\section*{Acknowledgements}
The author gratefully acknowledges Dr Silvia Butti for her supervision,
constructive feedback, and guidance throughout the MSc dissertation project
on which this work is based.

\end{document}